\PassOptionsToPackage{acceptedWithA}{tacl2018v2}
\newcommand{\journalstyle}{\usepackage{tacl2018v2}\usepackage{microtype}\usepackage{fontawesome5}}
\AtBeginDocument{\hyphenation{translation}}
\newcommand{\authorlink}[2]{\href{https://#2}{#1\hspace{0.35em}#2}}
\newcommand{\paperauthor}{Prabal Gupta \\ \textnormal{Ram Ji Enterprises Inc.} \\[2pt]
  \textnormal{\small\authorlink{\faGithub}{github.com/prabal-rje/cipher-lab-solver}\hspace{1.5em}%
    \authorlink{\faGlobe}{prabal.ca/cipher-lab}}}
\newcommand{\textlink}[1]{\href{https://#1}{{\urlstyle{same}\nolinkurl{#1}}}}
\newcommand{\paperpdfauthor}{Prabal Gupta}

\newcommand{\publiccoderepo}{and the web interface at \textlink{prabal.ca/cipher-lab}.}
\newcommand{\sourcelink}[1]{, \url{#1}}
\newcommand{\abstractrelease}{We also release an open-source library and web interface.}
\newcommand{\conclusionrelease}{We release the solver as an open-source library and web interface.}

\newcommand{\personalacknowledgment}{We thank Be{\'a}ta Megyesi, the DECODE/DECRYPT/DESCRYPT team (Stockholm University and Uppsala University), and the holding archives for archival access. }
\newcommand{\releaseplans}{Our code and benchmark scripts are available at \textlink{github.com/prabal-rje/cipher-lab-solver}, our transcriptions at \textlink{github.com/prabal-rje/branicki-1757}, }
\newcommand{\responsibilitystatement}{The author designed the experiments, verified all outputs, text, and citations, and takes full responsibility for the paper.}
\newcommand{\disclosuressection}{\par\smallskip
\noindent\textbf{Data Availability and Archival Credit.}
Most records come from DECODE
\citep{megyesi-etal-2019-decode,heder-megyesi-2022-decode}; Table~\ref{tab:archive-sources} lists all sources.
\personalacknowledgment Researchers can request the images from DECODE
and other materials from the holding archives.
\releaseplans\publiccoderepo

\noindent\textbf{AI Assistance Disclosure.}
AI assistants aided coding, GPU kernels, literature search, transcription, and manuscript preparation (language editing and writing suggestions).
\responsibilitystatement
  \let\fullnewpage\newpage\renewcommand{\newpage}{\let\newpage\fullnewpage}}
\newcommand{\paperappendices}{\clearpage\appendix\twocolumn[\begin{center}\Large\bfseries Appendix Category 1: Replication Details\end{center}\vspace{0.5em}]
\numberwithin{equation}{section}
\setcounter{table}{0}
\renewcommand{\thetable}{B\arabic{table}}
\renewcommand{\theHtable}{B\arabic{table}}
\renewcommand{\dbltopfraction}{0.9}
\setlength{\emergencystretch}{1em}
\providecommand{\appbullets}{%
  \setlength{\leftmargin}{1.2em}%
  \setlength{\labelwidth}{0.6em}%
  \setlength{\labelsep}{0.5em}%
  \setlength{\topsep}{2pt}%
  \setlength{\partopsep}{0pt}%
  \setlength{\itemsep}{2pt}%
  \setlength{\parsep}{0pt}}

\section{Model Details}
\label{app:inference}\label{app:regularization}

\subsection{Forward Recursion}
\label{app:transitions}

The likelihood of a passage sums over every way to divide it into cipher elements and every way to assign readings to them.
We compute this sum from left to right.
Let $x$ be a passage of $|x|$ glyphs, and let $h$ range over the $C$ contexts of the character 3-gram LM $P_3$.
The row vector $\alpha_j$ holds, for each context $h$, the total probability of all partial analyses of $x_{1:j}$ that end in $h$.

At each step, the model ignores a single glyph with probability $\eta$, or reads a cipher element of at most $K_c$ glyphs as some $u\in\mathcal U$.
The set $\mathcal U$ contains the single letters, the multi-letter readings, the marked word break \texttt{\_}, and the null $\emptyset$.
For $j=1,\dots,|x|$, the recursion is
\begin{align}
  \alpha_j ={}& \sum_{k=1}^{\min(j,K_c)}\sum_{u\in\mathcal U}
    \alpha_{j-k}\,\theta(x_{j-k+1:j}\mid u)\,T_u \nonumber\\
  &+ \eta\,b(x_j)\,\alpha_{j-1}.
  \label{eq:fwd}
\end{align}
Here $\theta(\cdot\mid u)$ is the channel distribution over cipher elements for $u$, and the matrix $T_u$ moves probability between LM contexts.
An ignored glyph is drawn from a uniform glyph distribution $b$ (Section~\ref{app:model-settings}) and leaves the context unchanged.
The recursion starts from the empty context, with $\alpha_0(\varepsilon)=1$ and $0$ elsewhere.
The passage likelihood is
\begin{equation}
  Z_\theta(x)=\sum_h \alpha_{|x|}(h).
\end{equation}

We build the transitions from the LM.
For a letter, the space, or a multi-letter reading $u$, let $h\oplus u$ be the context reached from $h$ after appending $u$, and define
\begin{equation}
  \begin{aligned}
    W_u(h,h\oplus u) &= \frac{a_u\,P_3(u\mid h)}{b_h},\\
    b_h &= 1+\sum_{|u|>1} a_u\,P_3(u\mid h),
  \end{aligned}
  \label{eq:wu}
\end{equation}
with all other entries of $W_u$ equal to $0$.
Inside a multi-letter reading, $P_3$ excludes the space and is renormalized.
The prevalence $a_u\in[0,1]$ scales the LM probability of a multi-letter reading, and $b_h$ makes the weights out of each context sum to $1$.
Single letters and the space stay fixed at $a_u=1$, and their probabilities already sum to $1$ under $P_3$; that sum is the leading $1$ in $b_h$.

A plaintext word space is marked by a cipher element with probability $p$ and left unmarked otherwise.
Let $\rho_h$ be the null rate in context $h$ ($\rho_{\mathrm{sp}}$ after a space and $\rho_{\mathrm{mid}}$ inside a word), and let $W_{\mathrm{sp}}$ be the matrix $W_u$ for the space.
With $G=(1-\eta)\operatorname{diag}(1-\rho_h)$, the three kinds of transition are
\begin{equation}
  \begin{aligned}
    T_u &= G\bigl(I+(1-p)W_{\mathrm{sp}}\bigr)W_u,\\
    T_{\mathtt{\_}} &= G\,p\,W_{\mathrm{sp}},\\
    T_\emptyset &= (1-\eta)\operatorname{diag}(\rho_h).
  \end{aligned}
\end{equation}
The first line covers letters and multi-letter readings; the factor $I+(1-p)W_{\mathrm{sp}}$ allows one unmarked space directly before the reading.
Both belong to the same step, so $G$ applies once and no null or ignored glyph can fall between them.
The second line covers a marked word break, and the third covers a null, which leaves the context unchanged.

Because the LM forbids two spaces in a row, every row of $\sum_{u\in\mathcal U}T_u+\eta I$ sums to $1$, so $Z_\theta(x)\le 1$.
Because each row of $T_u$ has at most two nonzero entries, forward--backward takes $O(|x|\,K_c\,|\mathcal U|\,C)$ time and $O(|x|\,C)$ memory per passage.

\subsection{Updating the Reading Weights}
\label{app:prevalences}\label{app:reading-weights}

The prevalence $a_u$ of a multi-letter reading also appears in the normalizers $b_h$, so its M-step has no closed form.
We use simultaneous minorize--maximize (MM) steps instead.
Let $N_u$ be the expected number of times reading $u$ is used, and let $M_h$ be the expected number of plaintext departures from context $h$, including both marked and unmarked spaces because $W_{\mathrm{sp}}$ shares the normalizer $b_h$.
The part of the expected complete-data log-likelihood that depends on the prevalences is
\begin{equation}
  \sum_{|u|>1} N_u\ln a_u-\sum_h M_h\ln b_h.
  \label{eq:mm-obj}
\end{equation}
Replacing each $\ln b_h$ with its tangent at the current weights gives a lower bound that separates across readings, and maximizing it on $[0,1]$ yields
\begin{equation}
  a_u \leftarrow \min\!\left\{1,\;
    \frac{N_u}{\sum_h M_h\,P_3(u\mid h)/b_h}\right\},
  \label{eq:mm-step}
\end{equation}
with $b_h$ held at its current value.
The cap keeps $a_u\in[0,1]$, and no step lowers Eq.~\eqref{eq:mm-obj}.

\subsection{Penalized Inference and Bounds}
\label{app:bounds}\label{app:penalty-update}

The consistency penalty encourages each cipher element $e$ to keep the same few readings across all of its occurrences $\mathcal O_e$ in the fitting text.
Let $q_o(u)$ be the posterior probability that span $o\in\mathcal O_e$ is segmented as $e$ and assigned $u$.
For a posterior $Q$ with these marginals, Eq.~\eqref{eq:consistency} charges $\mathcal R(Q)=\sum_{e,u}\sigma_e\max_{o\in\mathcal O_e} q_o(u)$.

Because the maximum ties together all occurrences of $e$, forward--backward cannot apply $\mathcal R(Q)$ directly.
We therefore introduce local dual penalties $d_o(u)$ for each occurrence and reading, satisfying
\begin{equation}
  d_o(u)\ge 0,\qquad \sum_{o\in\mathcal O_e} d_o(u)\le\sigma_e.
\end{equation}
For a given $d$, forward--backward multiplies $\theta(e\mid u)$ at span $o$ by $\exp(-d_o(u))$, yielding a partition function $Z_\theta^d(x_r)$ for each fitting passage $x_r$ and a penalized posterior $Q_d$.
Writing $q_o(u)$ for the marginals of $Q_d$ and $P$ for the unpenalized posterior, we compute
\begin{align}
  H(d) &= \sum_r \ln Z_\theta^d(x_r), \nonumber\\
  \Delta_{eu} &= \sigma_e\max_{o\in\mathcal O_e} q_o(u)
    -\sum_{o\in\mathcal O_e} d_o(u)\,q_o(u),
  \label{eq:entry-gap}
\end{align}
and combine them into the lower bound
\begin{align}
  L(d) &= H(d)-\sum_{e,u}\Delta_{eu} \nonumber\\
  &= \sum_r \ln Z_\theta(x_r) - D_{\mathrm{KL}}(Q_d\Vert P) - \mathcal R(Q_d).
  \label{eq:lower-bound}
\end{align}
The second line evaluates the penalized objective $J$ at $Q_d$, so $L(d)\le J$.
By weak duality, $J\le H(d)$.
The constraints on $d$ keep every gap $\Delta_{eu}\ge 0$, so $H(d)-L(d)$ bounds the remaining approximation error.
We use $L(d)$ as the fitting score in Figure~\ref{fig:sec6-diagnostics}.

To tighten both bounds, Algorithm~\ref{alg:joint-em} updates $d$ once per EM iteration and refines it after the last update.
We update each pair $(e,u)$ separately and drop $u$ from the notation.
We first remove each occurrence's current penalty from its log-odds and project onto the simplex with budget $\sigma_e$:
\begin{equation}
  \begin{aligned}
    v_o &= d_o+\ln\frac{q_o}{1-q_o},\\
    \hat d_o &= \max(0,\,v_o-\tau).
  \end{aligned}
  \label{eq:app-dual-update}
\end{equation}
The threshold $\tau$ is chosen so that $\sum_{o\in\mathcal O_e}\hat d_o=\sigma_e$, setting $\hat d_o=0$ wherever $q_o=0$.
If occurrences did not interact, the new penalties would cap every occurrence's log-odds at $\tau$.
Because occurrences interact through the LM and overlapping spans, we move halfway toward this target: $d_o\leftarrow(d_o+\hat d_o)/2$.

\section{Experimental Details}
\label{app:settings}\label{app:optimization}\label{app:corpora}\label{app:inputs}

\subsection{Ciphers, Corpora, and Splits}
\label{app:splits}

\noindent\textbf{Reference keys.}
Table~\ref{tab:archive-sources} lists who published each reference key. Contemporary clerk plaintexts corroborate \cipher{Ceva} and correct some entries of the published \cipher{Nunzio} and \cipher{Acciaiuoli} keys, and a second, independent solution corroborates \cipher{L'Abb\'e}.

\smallskip
\noindent\textbf{The Medici letter.}
\cipher{Cosimo~I} has no known key. The key in the same archive (DECODE R4033) belongs to earlier letters in a different cipher. The held-out letter (DECODE R4054, August 1539) names Biagio della Campana, Giovan Francesco da Mantova, Marzi, and Giulio, all documented in a poisoning accusation from the same year \citep[pp.~127, 133--135, 276--284]{ferrai-1882-cosimo}.

\begin{table*}[t]
  \let\cipher\textup
  \centering
  \footnotesize
  \setlength{\tabcolsep}{3pt}
  \begin{tabular}{@{}lllll@{}}
    \toprule
    \textbf{Cipher} & \textbf{Language} & \textbf{Date} & \textbf{Archive and record IDs} & \textbf{Reference key} \\
    \midrule
    \multicolumn{5}{@{}l}{\emph{Unsegmented benchmarks}} \\
    \cipher{Ceva}       & Italian & 1632--33 & DECODE R75, 14 of R5626--51 (AAV F346) & \citet{lasry-megyesi-kopal-2021-papal}$^*$ \\
    \cipher{Nunzio}     & Italian & 1736 & DECODE R26, R179--188 (AAV S423) & \citet{lasry-megyesi-kopal-2021-papal}$^*$ \\
    \cipher{Farnese}    & Italian & 1542 & DECODE R92 & \citet{klee-2026-farnese} \\
    \cipher{Acciaiuoli} & Italian & 1758--60 & DECODE R25, R195--201 (AAV P117) & \citet{lasry-megyesi-kopal-2021-papal}$^*$ \\
    \cipher{Bagno}      & Italian & 1652 & DECODE R5622 & George Lasry \citep{bourdeau-etal-2026-cyphersolver} \\
    \cipher{L'Abb\'e}   & French  & 1577 & BnF fr.~3198, nos.~30 \& 37 & Angus Robinson \citep{bourdeau-etal-2026-cyphersolver} \\
    \cipher{Kauderbach} & French  & 1754--56 & DECODE R1043--44, R2078 (KHA) & \citet{bourdeau-etal-2026-cyphersolver} \\
    \addlinespace
    \multicolumn{5}{@{}l}{\emph{Benchmarks with given sign boundaries}} \\
    \cipher{Zodiac-408} & English & 1969 & Public & Published plaintext \\
    \cipher{Borg}       & Latin   & 17th c.\ (?) & BAV Borg.\ lat.\ 898 & \citet{aldarrab-2017-manuscripts} \\
    \cipher{Copiale}    & German  & 18th c. & DECODE R2 (private collection) & \citet{knight-etal-2011-copiale} \\
    \addlinespace
    \multicolumn{5}{@{}l}{\emph{Historical case without a known key}} \\
    \cipher{Cosimo~I}   & Italian & 1538--39 & DECODE R4039--54 (not R4040, R4051) & None \\
    \addlinespace
    \multicolumn{5}{@{}l}{\emph{Polyphonic example (not evaluated)}} \\
    \cipher{Biglia}     & Italian & 1565 & Ambrosiana, Trotti 22, fols.\ 6v--7v & Brice Dudout \citep{bourdeau-etal-2026-cyphersolver} \\
    \bottomrule
  \end{tabular}
  \caption{Archival sources. $^*$:~with corrections and additions from \citet{bourdeau-etal-2026-cyphersolver}. We transcribed \cipher{Ceva} and \cipher{Cosimo~I} from the DECODE images. AAV: Archivio Apostolico Vaticano; BAV: Biblioteca Apostolica Vaticana; BnF: Biblioth\`eque nationale de France; KHA: Koninklijk Huisarchief.}
  \label{tab:archive-sources}
\end{table*}

\begin{table*}[t]
  \let\cipher\textup
  \centering
  \footnotesize
  \setlength{\tabcolsep}{2pt}
  \renewcommand{\arraystretch}{1.05}
  \begin{tabular*}{\textwidth}{@{\extracolsep{\fill}}lrlccccrrll@{}}
    \toprule
    \textbf{Cipher} &
    \shortstack{\textbf{Fit}\\\textbf{(glyphs)}} &
    \shortstack[l]{\textbf{Held-out split}\\\textbf{(glyphs)}} &
    \shortstack{\textbf{Regular}\\\textbf{entries} $n$} &
    \shortstack{\textbf{Width}\\\textbf{(glyphs)}} &
    \shortstack{\textbf{Reading}\\\textbf{(letters)}} &
    \shortstack{\textbf{Homophones}\\\textbf{(mean / max)}} &
    \shortstack{\textbf{Med.}\\\textbf{obs.}} &
    \textbf{Nulls} &
    \shortstack[l]{\textbf{Word}\\\textbf{break}} &
    \shortstack[l]{\textbf{Whole-word}\\\textbf{codes}} \\
    \midrule
    \multicolumn{11}{@{}l}{\emph{Unsegmented benchmarks}} \\
    \cipher{Ceva}       & 18,881 & R5635 (1,450)       & 71 & 1, 2, 3 & 1--4 & 2.1 / 3 & 82\phantom{.5}   & 10 & Yes (\texttt{6}) & 245 (3-digit) \\
    \cipher{Nunzio}     & 10,483 & R186--188 (7,400)   & 61 & 1, 2, 4 & 1--3 & 1.5 / 2 & 41.5 & 1 & No                & 167 (4-digit) \\
    \cipher{Farnese}    & 6,411  & None                & 29 & 1, 2\phantom{, 4} & 1--4 & 1.0 / 1 & 124\phantom{.5}  & 1 & No                & 3 abbrev.\ titles \\
    \cipher{Acciaiuoli} & 6,231  & R196--199 (1,762)   & 65 & 1, 2, 4 & 1--3 & 1.4 / 2 & 22\phantom{.5}   & 1 & No                & 107 (4-digit) \\
    \cipher{Bagno}      & 3,404  & None                & 46 & 1, 2, 4 & 1--5 & 1.3 / 3 & 15\phantom{.5}   & 0 & No                & 44 (4-digit) \\
    \cipher{L'Abb\'e}   & 911    & None                & 28 & 1, 2\phantom{, 4} & \padto{1--4}{1} & 1.3 / 2 & 15.5 & 0 & Yes (\texttt{6})  & 0 \\
    \cipher{Kauderbach} & 6,096  & None                & 56 & 1, 2\phantom{, 4} & 1--4 & 1.0 / 1 & 38\phantom{.5}   & 2 & No                & 0 \\
    \addlinespace
    \multicolumn{11}{@{}l}{\emph{Benchmarks with given sign boundaries (sizes in signs)}} \\
    \cipher{Zodiac-408} & 408    & None                 & \multicolumn{2}{c}{\phantom{1}54 distinct signs}  & \padto{1--4}{1} & 2.3 / 7 & 7.5 & 0 & No   & 0 \\
    \cipher{Borg}       & 10,812 & 25 pp.\ (7,809)     & \multicolumn{2}{c}{\phantom{1}49 distinct signs}  & \padto{1--4}{1+} & 1.0 / 1 & 24\phantom{.5}  & 0 & No   & Abbreviations \\
    \cipher{Copiale}    & 18,273 & 1,219 lines (52,210) & \multicolumn{2}{c}{136 distinct signs} & \padto{1--4}{1+} & 2.0 / 7 & 100\phantom{.5} & 21 & Yes & Logograms \\
    \addlinespace
    \multicolumn{11}{@{}l}{\emph{Historical case without a known key}} \\
    \cipher{Cosimo~I}   & 7,098  & R4054 (2,137)       & \multicolumn{8}{l@{}}{Continuous digits; key and entry statistics unknown} \\
    \bottomrule
  \end{tabular*}
  \caption{Cipher and key statistics for all eleven ciphers. \emph{Width} covers all cipher elements, including word breaks and whole-word codes. \emph{Homophones} gives the mean and maximum number of cipher elements per letter (1 means no homophones), and \emph{Med.\ obs.}\ is the median number of observations per regular entry in the fitting text. A reading length of $1+$ adds abbreviations or logograms to single letters, and a glyph in parentheses marks word breaks. For segmented ciphers, sign counts and medians cover every distinct symbol of the transcription, including capitals and punctuation marks.}
  \label{tab:cipher-stats}
\end{table*}

\begin{table*}[t]
  \centering
  \footnotesize
  \setlength{\tabcolsep}{4pt}
  \renewcommand{\arraystretch}{1.05}
  \begin{tabular*}{\textwidth}{@{\extracolsep{\fill}}lp{0.26\textwidth}p{0.26\textwidth}p{0.30\textwidth}@{}}
    \toprule
    \textbf{Language} & \multicolumn{3}{l@{}}{\textbf{Reference corpus (100,000 words each)}} \\
    \midrule
    Italian & \multicolumn{3}{l@{}}{Six HistCorp Gutenberg works, 1783--1875 (Morpurgo, Radcliffe in translation, legal texts, Bey, Sacchi, Azeglio)} \\
    Venetian & \multicolumn{3}{l@{}}{\emph{I diarii} \citep{sanudo-1879-diarii}, for the LM mismatch test in Figure~\ref{fig:ablations}} \\
    French  & \multicolumn{3}{l@{}}{Eight HistCorp Paris texts (74,989 words) and PPCHF \emph{Bayart}, 1527 (25,011 words)} \\
    English & \multicolumn{3}{l@{}}{Wikipedia 2016 (Leipzig Corpora Collection), for \cipher{Zodiac-408}} \\
    Latin   & \multicolumn{3}{l@{}}{CLTK \emph{Caesar}, for \cipher{Borg}} \\
    German  & \multicolumn{3}{l@{}}{GerManC, for \cipher{Copiale}} \\
    \midrule
    \textbf{Cipher} & \textbf{Fit} & \textbf{Development} & \textbf{Held-out} \\
    \midrule
    \cipher{Ceva}    & 18,881 glyphs            & 3,418 glyphs            & R5635 (1,450 glyphs) \\
    \cipher{Borg}    & 40 pages (10,812 signs) & 10 pages (2,953 signs) & 25 pages (7,809 signs) \\
    \cipher{Copiale} & 450 lines (18,273 signs) & 100 lines (4,377 signs) & 1,219 lines (52,210 signs) \\
    \bottomrule
  \end{tabular*}
  \caption{Reference corpora, and full splits of the three ciphers with a development split.}
  \label{tab:app-corpora}
\end{table*}

\smallskip
\noindent\textbf{Reference corpora.}
Each reference corpus contains 100,000 words (Table~\ref{tab:app-corpora}).
They come from HistCorp \citep{pettersson-megyesi-2018-histcorp}, Leipzig \citep{goldhahn-etal-2012-leipzig}, CLTK \citep{johnson-etal-2021-cltk}, GerManC \citep{scheible-etal-2011-germanc}, and PPCHF \citep{kroch-santorini-2021-ppchf}.
The Italian works were verified free of Medici target names and phrases, which keeps those targets out of the LM.
Text normalization lowercases all letters and, for Italian, French, and Latin, folds historical \texttt{v}$\to$\texttt{u} and \texttt{j}$\to$\texttt{i}.

\smallskip
\noindent\textbf{Artificial ciphers.}
For Table~\ref{tab:artificial}, we encipher passages of Sanudo's diaries \citeyearpar{sanudo-1879-diarii}, reports of Venetian ambassadors \citep{segarizzi-1912-relazioni}, and Voltaire's letters \citeyearpar{voltaire-1880-correspondance} with random keys, without our LM.
Two copies of each cipher follow it in element and reading lengths, homophones, nulls, word breaks, whole-word codes, and \emph{Med.\ obs.}\ (Table~\ref{tab:cipher-stats}); 2\% of their glyphs are errors.
All their whole-word codes count in the scores, unlike the unread historical ones.
For Figure~\ref{fig:artificial}, we encipher one passage of Voltaire's letters as in the \cipher{L'Abb\'e} cipher and add homophones, random in each run.
We do not use HistCiph \citep{bruton-etal-2026-histciph}: its codes stand for single letters, and its texts come from HistCorp, like most texts of our LM.

\smallskip
\noindent\textbf{Splits and passages.}
\cipher{Ceva}, \cipher{Nunzio}, and \cipher{Acciaiuoli} exclude the held-out letters in Table~\ref{tab:cipher-stats} during fitting; the other four unsegmented ciphers fit on all available passages.
\cipher{Ceva}, \cipher{Borg}, and \cipher{Copiale} also keep a development split excluded from fitting (Table~\ref{tab:app-corpora}); no reported result uses it.
The \cipher{Copiale} split omits 50 catchword lines. We remove the word spaces of \cipher{Borg}.
\cipher{Cosimo~I} fits on 13 letters and holds out R4054 for decoding.
Passages are split at archival gaps and, in some ciphers, at line breaks, and LM context resets at intervals of at most 1,000 glyphs.

\subsection{Model Settings and Optimization}
\label{app:model-settings}

\noindent\textbf{Settings.}
Table~\ref{tab:app-settings} lists all settings, seeds, and software versions.
On segmented ciphers, every cipher element is one glyph, so $K_c$ has no effect. Ignored glyphs ($\eta = 0$) and the length term of the penalty are also turned off.

\begin{table*}[t]
  \centering
  \footnotesize
  \setlength{\tabcolsep}{4pt}
  \renewcommand{\arraystretch}{1.05}
  \begin{tabular*}{\textwidth}{@{\extracolsep{\fill}}lp{0.79\textwidth}@{}}
    \toprule
    \textbf{Setting} & \textbf{Value} \\
    \midrule
    \multicolumn{2}{@{}l}{\emph{Model and inventory}} \\
    Language model & Unpruned character 3-gram, absolute discount $0.75$, adjacent spaces forbidden \\
    Length limits & $K_c = K_p = 4$ for all EM solvers and all ten benchmarks \\
    Letter strings in $\mathcal U$ & The 150 most frequent at each length from two to four \\
    Words in $\mathcal U$ & Every word of length at most $K_p$ with frequency at least $2\%$ (deduplicated) \\
    Cipher elements & All single fitting glyphs and every 2--4-glyph substring occurring at least twice in the fitting text \\
    Ignored-glyph rate $\eta$ & $0.02$ for the first 25 warmup updates, then learned in $[10^{-40}, 0.05]$ \\
    \addlinespace
    \multicolumn{2}{@{}l}{\emph{Initialization}} \\
    Starts and updates & $R = 100$ parallel starts for $T = 500$ updates, with identical budgets for plain EM \\
    Initial keys & $\mathrm{Dirichlet}(1)$; with hidden boundaries, 50 uniform starts and 50 across 25 slopes $\gamma \in [-0.5, 4.5]$ \\
    Word-break rate $p$ & Alternates between $0$ and $0.5$ across all 100 starts \\
    Null rates $\rho_{\mathrm{mid}}$, $\rho_{\mathrm{sp}}$ & Both start at $0.05$, capped at $0.5$ \\
    Prevalences $a_u$ & Start at $0.5$ for longer readings \\
    \addlinespace
    \multicolumn{2}{@{}l}{\emph{Optimization and runs}} \\
    MM steps & Five per EM iteration \\
    Marginal clipping & Active $q_o$ clipped to $[10^{-300}, 1-10^{-15}]$ \\
    Final refinement & Four steps \\
    Runs & Three per benchmark, with seeds 1601, 1602, and 1603 (CrypTool~2 and CTTS take no seed) \\
    Hardware & One NVIDIA H100 GPU (80~GB) per EM fit; 2--97 minutes for joint EM, at most 36 for EM baselines \\
    Software & Python~3.12, PyTorch~2.15.0, NumPy~2.5.5, SentencePiece~0.2.3 \\
    \addlinespace
    \multicolumn{2}{@{}l}{\emph{Baselines}} \\
    \emph{Unig} and \emph{W2} & SentencePiece vocabulary size in $\{64, 96, \ldots, 256\}$; with $^*$ (Table~\ref{tab:baseline-breakdown}), also $\{20, 24, \ldots, 60\}$ \\
    CrypTool~2 & Commit \texttt{4c8f2bb}, .NET~8; nulls enabled; 100 restarts of 500,000 simulated-annealing steps; 3- to 5-gram LMs; 4~physical CPU cores (2--89 minutes per run) \\
    CTTS & Commit \texttt{d8b7d77}, Java~21; no automatic nulls; up to 7 homophones per letter; at most 128 cipher symbols (Italian); one 300-second run with 3 threads; 4- to 6-gram LMs; 4~physical CPU cores \\
    \bottomrule
  \end{tabular*}
  \caption{Model, optimization, and baseline settings.}
  \label{tab:app-settings}
\end{table*}

\smallskip
\noindent\textbf{Ignored glyphs.}
An ignored glyph $g$ is drawn from a uniform distribution, $b(g) = 1/(V+1)$, where $V$ is the number of observed glyph types, reserving one slot for unseen glyphs.
The lower bound on $\eta$ (Table~\ref{tab:app-settings}) keeps batched GPU forward--backward finite without measurably affecting the objective.

\smallskip
\noindent\textbf{Initialization.}
With hidden boundaries, half of the starts use uniform draws, and half give each element length $\ell$ a total weight in proportion to $\exp[-\gamma(\ell-1)]$, shared at random among the elements of that length.
Positive slopes $\gamma$ favor short elements, and negative slopes favor long ones.
Starts initialized at $p = 0$ stay at $0$, so half of all starts fit a key without a marked word break.

\subsection{Decoding and Evaluation Metrics}
\label{app:metrics}

EM solvers decode with Viterbi search, using the fitted key and $d = 0$, and then read each cipher element with its discrete key entry (Section~\ref{sec:method-opt}). The other baselines apply their learned token mapping directly. We measure the output with four metrics:
\begin{list}{\textbullet}{\appbullets}
  \item \emph{Character accuracy} compares unspaced, normalized letters with the gold plaintext, which keeps the expansions of whole-word codes. On unsegmented ciphers, parts that the reference key leaves unread or uncertain do not count, for any solver. We measure it on held-out passages where a cipher has them and on fitting passages otherwise. Character accuracy can fall below zero when a solver makes more errors than there are letters; we report such values as 0.
  \item \emph{Key accuracy} is the percentage of regular key entries that a solver recovers. A missing entry counts as wrong. We exclude whole-word codes (except the abbreviated titles in \cipher{Farnese}), the separator \texttt{6} in \cipher{Ceva}, and unused or uncertain entries in \cipher{Bagno} and \cipher{Kauderbach}.
  \item \emph{Weighted key accuracy} weights each of these entries by how often it occurs in the same passages.
  \item \emph{Cipher element accuracy} is the percentage of gold cipher elements that a solver both cuts exactly and reads correctly.
\end{list}
{\widowpenalty=10000 \clubpenalty=10000 We report the last three on unsegmented ciphers only. They count a null and a word break as the same reading, because neither adds a letter.\par}

\subsection{Baselines}
\label{app:baselines}

\noindent\textbf{Segmentation and selection.}
On unsegmented ciphers, all four pre-segmented baselines run under three automatic segmentations:
\begin{list}{\textbullet}{\appbullets}
  \item \emph{Unig} trains deterministic SentencePiece Unigram \citep{kudo-2018-subword,aldarrab-may-2022-segmenting} on fitting passages only, with a maximum token length of four glyphs.
  \item \emph{W2} trains the same model with a maximum token length of two glyphs.
  \item \emph{Pairs} cuts each passage left to right into non-overlapping two-glyph tokens.
\end{list}
For \emph{Unig} and \emph{W2}, we choose the vocabulary $\mathcal V$ among the sizes in Table~\ref{tab:app-settings} that minimizes
\begin{equation}
  \mathrm{NLL}_{\mathrm{fit}} + \sum_{|t|>1}\bigl(|t|\,H_1 + \ln|\mathcal V|\bigr),
\end{equation}
where $\mathrm{NLL}_{\mathrm{fit}}$ is the empirical negative log-likelihood of the fitting text, the sum runs over distinct multi-glyph token types $t$, and $H_1$ is the fitting unigram glyph entropy in nats.
Table~\ref{tab:baseline-breakdown} lists each baseline's highest-accuracy segmentation and LM order on every archive.

\smallskip
\noindent\textbf{Plain EM on \cipher{Zodiac-408}.}
\citet[p.~875]{berg-kirkpatrick-klein-2013-decipherment} build their LM from Google N-grams and ``a small corpus (about 2K words) of plaintext messages authored by the Zodiac killer,'' and it ``favors the Zodiac corpus with weight 0.9.''
They also add 0.1 to the expected counts, a value tuned on automatically generated ciphers.
The killer's other messages share phrases, vocabulary, and style with the solved text.
Our rerun of their setup (Table~\ref{tab:zodiac-lm}) uses general text from Wikipedia and mixes the n-gram orders equally.
In Table~\ref{tab:main-results}, our plain EM uses the LM of joint EM, built only from the general reference text (Wikipedia), and no smoothing during EM.

\smallskip
\noindent\textbf{CrypTool~2 and CTTS.}
Table~\ref{tab:app-settings} lists the version, budget, and structural limits of each tool.
The symbol cap of the Italian CTTS configuration rules out \emph{Pairs} on \cipher{Farnese}.
Table~\ref{tab:own-data} repeats the runs with each tool's own language data.
CrypTool~2 stops after a fixed number of steps, but CTTS keeps searching until we stop it.
Searching up to three times longer (by pooling three runs) does almost nothing: on all seven unsegmented ciphers (Table~\ref{tab:main-results}), it adds only one to two points on average.

\smallskip
\noindent\textbf{Segment before Joint EM.}
This baseline runs joint EM on fixed multi-glyph tokens; single-glyph skipping is therefore disabled ($\eta = 0$).

\smallskip
\noindent\textbf{Single-letter ceilings.}
For Table~\ref{tab:ceilings}, we fix each tool's strongest segmentation and solve a span-aligned maximum-weight assignment from token types to single letters.
The assignment obeys that tool's structural limits: optional nulls for CrypTool~2, and up to seven homophones per letter with no automatic nulls for CTTS.

\subsection{Error Injection}
\label{app:errors}

For the error-robustness stress test (Figure~\ref{fig:ablations} and Figure~\ref{fig:sec6-diagnostics}a), we inject balanced glyph errors into unsegmented \cipher{Ceva} at rates of $0\%$, $5\%$, $10\%$, and $15\%$, and into \cipher{Farnese} and \cipher{Bagno} at $5\%$ and $10\%$.
Each error type accounts for about one third:
\begin{list}{\textbullet}{\appbullets}
  \item A \emph{substitution} replaces a glyph with a different one drawn uniformly from the fitting alphabet.
  \item A \emph{deletion} removes a glyph.
  \item An \emph{insertion} places a uniformly drawn different glyph before the position.
\end{list}
Errors are nested within each run seed, so the $5\%$ errors are a subset of the $10\%$ errors, which are a subset of the $15\%$ errors.
The baselines keep their best settings from the text without errors, but retrain the segmentation.

\clearpage
\tightfloatpages
\stepcounter{section}
\setcounter{table}{0}
\renewcommand{\thetable}{C\arabic{table}}
\renewcommand{\theHtable}{C\arabic{table}}
\setcounter{figure}{0}
\renewcommand{\thefigure}{C\arabic{figure}}
\renewcommand{\theHfigure}{C\arabic{figure}}

\begin{table*}[p]
  \centering
  {\Large\bfseries Appendix Category 2 (Appendix C): Complementary Tables and Figures\par}
  \bigskip
  \footnotesize
  \setlength{\tabcolsep}{2.2pt}
  \renewcommand{\arraystretch}{1.05}
  \begin{tabular*}{\textwidth}{@{\extracolsep{\fill}}lccccc@{}}
    \toprule
    \textbf{Cipher} &
    \textbf{Joint EM} &
    \textbf{Seg.\ bef.\ Joint EM} &
    \textbf{Plain EM} &
    \textbf{CrypTool~2} &
    \textbf{CTTS} \\
    \midrule
    \multicolumn{6}{@{}l}{\textbf{Unsegmented ciphers} \quad (Character accuracy, \%)} \\
    \cipher{Ceva} & 64.6--66.3 & 47.4--50.3 \padto{(Unig)}{(Unig)} & \phantom{0}6.8--18.6 \padto{(Pairs)}{(W2)} & 45.4--46.6 \padto{(Pairs, 4g)}{(W2, 5g)} & 38.4--38.7 \padto{(Pairs, 4g)}{(W2, 5g)} \\
    \cipher{Nunzio} & 75.3--75.7 & 56.5--58.2 \padto{(Unig)}{(W2)} & 14.8--20.8 \padto{(Pairs)}{(Unig)} & 27.6--27.9 \padto{(Pairs, 4g)}{(W2, 3g)} & 34.5--39.2 \padto{(Pairs, 4g)}{(Pairs, 5g)} \\
    \cipher{Farnese} & 69.9--71.3 & 52.0--56.9 \padto{(Unig)}{(W2$^*$)} & 38.3--56.0 \padto{(Pairs)}{(W2$^*$)} & 22.5--22.8 \padto{(Pairs, 4g)}{(W2, 5g)} & 54.6--58.2 \padto{(Pairs, 4g)}{(W2$^*$, 5g)} \\
    \cipher{Acciaiuoli} & 67.0--69.7 & 48.6--57.3 \padto{(Unig)}{(W2)} & 39.2--45.5 \padto{(Pairs)}{(W2)} & 23.8--54.4 \padto{(Pairs, 4g)}{(W2$^*$, 5g)} & 55.1--55.1 \padto{(Pairs, 4g)}{(W2, 5g)} \\
    \cipher{Bagno} & 64.8--65.9 & 51.9--53.8 \padto{(Unig)}{(W2$^*$)} & 46.8--51.5 \padto{(Pairs)}{(W2$^*$)} & 27.5--30.2 \padto{(Pairs, 4g)}{(W2, 4g)} & 59.5--59.5 \padto{(Pairs, 4g)}{(W2$^*$, 6g)} \\
    \cipher{L'Abb\'e} & 82.0--82.9 & 69.6--78.6 \padto{(Unig)}{(W2$^*$)} & \phantom{0}0.0--45.6 \padto{(Pairs)}{(W2$^*$)} & 23.5--32.9 \padto{(Pairs, 4g)}{(W2$^*$, 3g)} & 78.8--78.8 \padto{(Pairs, 4g)}{(W2$^*$, 6g)} \\
    \cipher{Kauderbach} & 52.2--54.9 & 57.3--63.4 \padto{(Unig)}{(W2$^*$)} & 30.5--50.9 \padto{(Pairs)}{(W2)} & 26.9--30.8 \padto{(Pairs, 4g)}{(W2$^*$, 4g)} & 50.7--57.4 \padto{(Pairs, 4g)}{(W2$^*$, 5g)} \\
    \midrule
    \multicolumn{6}{@{}l}{\textbf{Segmented ciphers} \quad (Character accuracy, \%)} \\
    \cipher{Zodiac-408} & \phantom{0}8.8--40.4 & -- & \phantom{0}0.0--2.7\phantom{0} \phantom{(Pairs)} & 23.5--31.1 \padto{(Pairs, 4g)}{(4g)} & 15.0--96.3 \padto{(Pairs, 4g)}{(5g)} \\
    \cipher{Zodiac-408} ($K_p=1$) & 86.5--86.5 & -- & 17.2--38.0 \phantom{(Pairs)} & 23.5--31.1 \padto{(Pairs, 4g)}{(4g)} & 15.0--96.3 \padto{(Pairs, 4g)}{(5g)} \\
    \cipher{Borg} & 95.6--96.2 & -- & 95.4--95.6 \phantom{(Pairs)} & 30.5--30.8 \padto{(Pairs, 4g)}{(3g)} & 97.0--97.0 \padto{(Pairs, 4g)}{(5g)} \\
    \cipher{Copiale} & 92.6--92.6 & -- & 37.4--40.0 \phantom{(Pairs)} & 43.8--47.0 \padto{(Pairs, 4g)}{(4g)} & 70.5--70.9 \padto{(Pairs, 4g)}{(5g)} \\
    \bottomrule
  \end{tabular*}
  \caption{Range of character accuracy (\%) across three runs for Table~\ref{tab:main-results}, with each baseline's strongest segmentation (Unig, Pairs, W2; Section~\ref{app:baselines}) and LM order (3g--6g). $^*$:~with the smaller vocabulary sizes in Table~\ref{tab:app-settings}.}
  \label{tab:baseline-breakdown}
\end{table*}

\begin{table*}[p]
  \centering
  \footnotesize
  \setlength{\tabcolsep}{3.0pt}
  \renewcommand{\arraystretch}{1.05}
  \begin{tabular*}{\textwidth}{@{\extracolsep{\fill}}lcccccc@{}}
    \toprule
    \textbf{Cipher} & $n$ &
    \textbf{Joint EM} &
    \textbf{Seg.\ bef.\ Joint EM} &
    \textbf{Plain EM} &
    \textbf{CrypTool~2} &
    \textbf{CTTS} \\
    \midrule
    \multicolumn{7}{@{}l}{\textbf{Unsegmented ciphers} \quad (Key \% / Weighted Key \%)} \\
    \cipher{Ceva} & 71 & \textbf{89 / 96} & 76 / 90 & 38 / 60 & 51 / 72 & 49 / 68 \\
    \cipher{Nunzio} & 61 & \textbf{85 / 98} & 59 / 87 & \phantom{0}8 / 19 & 11 / 21 & 36 / 52 \\
    \cipher{Farnese} & 29 & \textbf{66 / 96} & 52 / 85 & 45 / 72 & \phantom{0}3 / \phantom{0}7 & 52 / 87 \\
    \cipher{Acciaiuoli} & 65 & \textbf{55 / 83} & 31 / 70 & 25 / 57 & 26 / 58 & 31 / 60 \\
    \cipher{Bagno} & 46 & \textbf{50 / 89} & 37 / 79 & 28 / 73 & 13 / 45 & 33 / 77 \\
    \cipher{L'Abb\'e} & 28 & \textbf{89 / 99} & 68 / 91 & 46 / 64 & 14 / 25 & 68 / 85 \\
    \cipher{Kauderbach} & 56 & 48 / 74 & \textbf{50 / 77} & 27 / 52 & \phantom{0}9 / 21 & 29 / 56 \\
    \bottomrule
  \end{tabular*}
  \caption{Unweighted and frequency-weighted key accuracy (\%) on the seven unsegmented ciphers, median of three runs ($n$: regular key entries; metrics defined in Section~\ref{app:metrics}).}
  \label{tab:full-metrics}
\end{table*}

\begin{table*}[p]
  \centering
  \footnotesize
  \setlength{\tabcolsep}{4.0pt}
  \renewcommand{\arraystretch}{1.05}
  \begin{tabular*}{\textwidth}{@{\extracolsep{\fill}}lccc@{}}
    \toprule
    \textbf{Cipher} &
    \textbf{Joint EM (ref.)} &
    \textbf{CrypTool~2 (actual / ceiling)} &
    \textbf{CTTS (actual / ceiling)} \\
    \midrule
    \multicolumn{4}{@{}l}{\textbf{Unsegmented ciphers} \quad (Cipher element accuracy, \%)} \\
    \cipher{Ceva} & 79 & 45 / 47 & 39 / 40 \\
    \cipher{Nunzio} & 84 & 19 / 64 & 25 / 28 \\
    \cipher{Farnese} & 73 & \phantom{0}3 / 41 & 45 / 46 \\
    \cipher{Acciaiuoli} & 72 & 53 / 61 & 56 / 56 \\
    \cipher{Bagno} & 76 & 24 / 54 & 70 / 73 \\
    \cipher{L'Abb\'e} & 86 & 20 / 86 & 76 / 77 \\
    \cipher{Kauderbach} & 55 & 18 / 60 & 54 / 57 \\
    \bottomrule
  \end{tabular*}
  \caption{Cipher element accuracy (\%; Section~\ref{app:metrics}), median of three runs. The \emph{ceiling} is the highest value that each tool could reach with one letter per token under its segmentation in Table~\ref{tab:baseline-breakdown} (Section~\ref{app:baselines}).}
  \label{tab:ceilings}
\end{table*}

\clearpage

\begin{table*}[t]
  \centering
  \footnotesize
  \setlength{\tabcolsep}{3.0pt}
  \renewcommand{\arraystretch}{1.05}
  \begin{tabular*}{\textwidth}{@{\extracolsep{\fill}}lrrrlrrl@{}}
    \toprule
    & & \multicolumn{3}{c}{\textbf{CrypTool~2}} & \multicolumn{3}{c}{\textbf{CTTS}} \\
    \cmidrule(lr){3-5} \cmidrule(l){6-8}
    \textbf{Cipher} & \textbf{Joint EM} & \textbf{Our text} & \textbf{Own data} & \textbf{Range (choice)} & \textbf{Our text} & \textbf{Own data} & \textbf{Range (choice)} \\
    \midrule
    \multicolumn{8}{@{}l}{\textbf{Unsegmented ciphers} \quad (Character accuracy, \%)} \\
    \cipher{Ceva} & \textbf{65.9} & 46.2 & 30.1 & 29.7--31.9 (W2, 4g) & 38.6 & 39.5 & 19.0--43.6 (Unig, 6g) \\
    \cipher{Nunzio} & \textbf{75.4} & 27.8 & 29.0 & 28.6--29.6 (W2, 4g) & 36.4 & 36.7 & 35.2--38.2 (Pairs, 5g) \\
    \cipher{Farnese} & \textbf{70.0} & 22.8 & 23.1 & 22.6--23.3 (W2$^*$, 3g) & 58.2 & 57.7 & 56.9--57.7 (W2$^*$, 5g) \\
    \cipher{Acciaiuoli} & \textbf{69.6} & 51.9 & 46.5 & 37.5--47.2 (W2$^*$, 5g) & 55.1 & 57.0 & 55.9--58.0 (W2, 6g) \\
    \cipher{Bagno} & \textbf{65.5} & 30.0 & 35.4 & 34.5--38.9 (W2$^*$, 5g) & 59.5 & 62.5 & 62.5--62.5 (W2$^*$, 6g) \\
    \cipher{L'Abb\'e} & \textbf{82.0} & 29.3 & 24.7 & 21.7--26.7 (W2, 4g) & 78.8 & 78.6 & 78.6--78.6 (W2$^*$, 5g) \\
    \cipher{Kauderbach} & 54.0 & 29.7 & 27.3 & 25.7--27.4 (Unig, 3g) & 56.5 & \textbf{56.6} & 51.7--57.0 (W2, 6g) \\
    \addlinespace[2pt]
    \emph{Average} & \textbf{68.9} & 34.0 & 30.9 &  & 54.7 & 55.5 &  \\
    \emph{$p$-value} &  & 0.016 & 0.016 &  & 0.031 & 0.031 &  \\
    \midrule
    \multicolumn{8}{@{}l}{\textbf{Segmented ciphers} \quad (Character accuracy, \%)} \\
    \cipher{Zodiac-408} & 34.3 & 30.9 & 92.9 & 84.8--93.9 (5g) & 90.9 & \textbf{96.6} & 96.6--96.6 (5g) \\
    \cipher{Borg} & 95.8 & 30.5 & 48.0 & 36.1--48.0 (5g) & \textbf{97.0} & \textbf{97.0} & 97.0--97.0 (4g) \\
    \cipher{Copiale} & \textbf{92.6} & 47.0 & 47.9 & 47.2--47.9 (4g) & 70.9 & 69.9 & 69.6--69.9 (6g) \\
    \bottomrule
  \end{tabular*}
  \caption{CrypTool~2 and CTTS with our reference text (as in Table~\ref{tab:main-results}) and with the language data that each tool ships: character accuracy (\%), median of three runs, at the best segmentation and LM order. Ranges and choices belong to the tools' own data (notation as in Table~\ref{tab:baseline-breakdown}). The $p$-values are defined as in Table~\ref{tab:main-results}.}
  \label{tab:own-data}
\end{table*}

\begin{table*}[t]
  \centering
  \footnotesize
  \renewcommand{\arraystretch}{1.05}
  \begin{tabular*}{\textwidth}{@{\extracolsep{\fill}}lcc@{}}
    \toprule
    \textbf{Reference text for the LM} & \textbf{Most likely of 100 starts (average)} & \textbf{Most likely of 1,000 starts} \\
    \midrule
    General text (Wikipedia) & 43.9 & 50.7 \\
    General text and the Zodiac killer's other letters & 85.3 & 91.7 \\
    \bottomrule
  \end{tabular*}
  \caption{Plain EM on \cipher{Zodiac-408} in our rerun of the setup of \citet{berg-kirkpatrick-klein-2013-decipherment} (Section~\ref{app:baselines}): character accuracy (\%). The first column of values is an average over many draws of 100 starts.}
  \label{tab:zodiac-lm}
\end{table*}

\begin{table*}[t]
  \centering
  \footnotesize
  \setlength{\tabcolsep}{3.0pt}
  \renewcommand{\arraystretch}{1.05}
  \begin{tabular*}{\textwidth}{@{\extracolsep{\fill}}lrccccc@{}}
    \toprule
    \textbf{Reading} & $n$ &
    \textbf{Joint EM} &
    \textbf{Seg.\ bef.\ Joint EM} &
    \textbf{Plain EM} &
    \textbf{CrypTool~2} &
    \textbf{CTTS} \\
    \midrule
    One letter & 10,723 & \textbf{82 / 80} & 75 / 71 & 69 / 49 & 68 / 20 & 68 / 65 \\
    Two letters & 1,983 & \textbf{84 / 63} & 79 / 48 & 75 / 17 & 77 / \phantom{0}0 & 73 / \phantom{0}0 \\
    Three or more letters & 518 & \textbf{72 / 18} & 46 / \phantom{0}0 & 56 / \phantom{0}0 & 48 / \phantom{0}0 & 56 / \phantom{0}0 \\
    Whole-word codes & 262 & \textbf{56 / \phantom{0}0} & \phantom{0}0 / \phantom{0}0 & 24 / \phantom{0}0 & \phantom{0}0 / \phantom{0}0 & \phantom{0}0 / \phantom{0}0 \\
    \addlinespace[2pt]
    All, with nulls and word breaks & 14,963 & \textbf{81 / 73} & 72 / 63 & 66 / 37 & 67 / 16 & 63 / 47 \\
    \bottomrule
  \end{tabular*}
  \caption{Cipher elements with correct boundaries / with correct boundaries and reading (\%), by length of the reading, pooled over the seven unsegmented ciphers, median of three runs ($n$: cipher elements; Section~\ref{app:metrics}). Settings as in Table~\ref{tab:baseline-breakdown}.}
  \label{tab:by-length}
\end{table*}

\begin{figure*}[p]
  \centering
  \includegraphics[width=\textwidth,trim=0 7pt 0 9pt,clip]{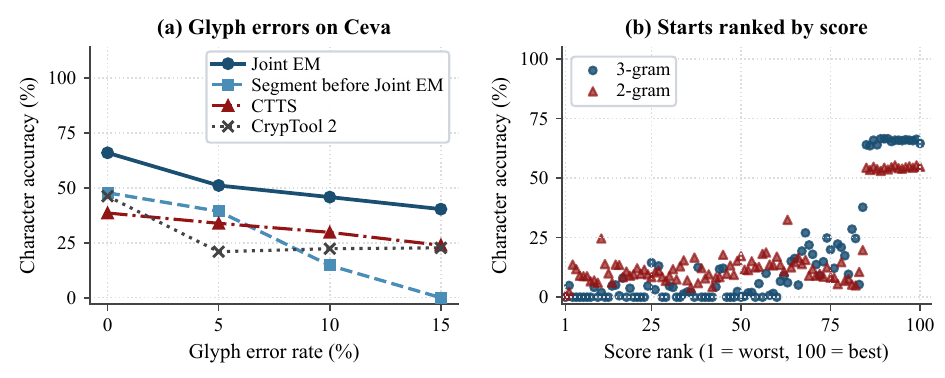}\vspace{-2pt}
  \caption{Error sensitivity and start ranking on unsegmented \cipher{Ceva}. (a)~Character accuracy as we replace, remove, or add glyphs in equal shares (Section~\ref{app:errors}). (b)~All 100 starts of one run, ranked by fitting score $L(d)$ under a 2-gram and 3-gram LM.}
  \label{fig:sec6-diagnostics}
\end{figure*}

\clearpage

\begin{table*}[p]
  \centering
  \footnotesize
  \setlength{\tabcolsep}{3.0pt}
  \renewcommand{\arraystretch}{1.05}
  \begin{tabular*}{\textwidth}{@{\extracolsep{\fill}}llrrrrrrr@{}}
    \toprule
    \textbf{Copy of} & \textbf{Text} & \textbf{Glyphs} & \textbf{Med.\ obs.} & \textbf{Joint EM} & \textbf{Seg.\ bef.\ Joint EM} & \textbf{Plain EM} & \textbf{CrypTool~2} & \textbf{CTTS} \\
    \midrule
    \cipher{Ceva} & Sanudo & 21,750 & 82 & \textbf{53.5} & 42.1 & 19.4 & 38.9 & 37.2 \\
    \cipher{Ceva} & Reports & 23,001 & 82 & \textbf{56.2} & 53.9 & 25.0 & 38.2 & 41.6 \\
    \cipher{Nunzio} & Sanudo & 10,080 & 42 & \textbf{49.7} & 41.1 & 16.0 & 25.7 & 30.4 \\
    \cipher{Nunzio} & Reports & 9,635 & 42 & \textbf{58.9} & 53.9 & 32.6 & 46.4 & 45.8 \\
    \cipher{Farnese} & Sanudo & 7,158 & 124 & \textbf{67.0} & 54.7 & 43.2 & 32.4 & 66.3 \\
    \cipher{Farnese} & Reports & 6,106 & 124 & \textbf{81.0} & 71.3 & 33.9 & 24.6 & 64.0 \\
    \cipher{Acciaiuoli} & Sanudo & 7,152 & 22 & 39.8 & 29.6 & 20.6 & 27.8 & \textbf{42.8} \\
    \cipher{Acciaiuoli} & Reports & 5,884 & 22 & \textbf{57.7} & 49.6 & 22.2 & 29.5 & 43.8 \\
    \cipher{Bagno} & Sanudo & 3,399 & 15 & 54.3 & 54.7 & 42.4 & 35.2 & \textbf{55.2} \\
    \cipher{Bagno} & Reports & 3,215 & 15 & 55.1 & 53.8 & 31.6 & 31.2 & \textbf{57.8} \\
    \cipher{L'Abb\'e} & Voltaire & 854 & 15.5 & \textbf{87.7} & 84.5 & 23.9 & 85.5 & 80.0 \\
    \cipher{L'Abb\'e} & Voltaire & 883 & 16 & \textbf{86.8} & 75.2 & 11.2 & 53.8 & 76.9 \\
    \cipher{Kauderbach} & Voltaire & 6,040 & 38 & 67.6 & \textbf{73.3} & 37.6 & 28.1 & 38.7 \\
    \cipher{Kauderbach} & Voltaire & 6,358 & 38 & 58.0 & \textbf{66.7} & 29.6 & 31.5 & 38.2 \\
    \addlinespace[2pt]
    \emph{Average} & & & & \textbf{62.4} & 57.5 & 27.8 & 37.8 & 51.3 \\
    \emph{$p$-value} & & & & & 0.078 & 0.016 & 0.016 & 0.031 \\
    \multicolumn{4}{@{}l}{\emph{Average weighted key accuracy}} & \textbf{90.7} & 83.2 & 43.4 & 42.1 & 64.8 \\
    \bottomrule
  \end{tabular*}
  \caption{Character accuracy (\%) on artificial copies of the unsegmented ciphers, one run each (Section~\ref{app:splits}). \emph{Med.\ obs.}\ is defined in Table~\ref{tab:cipher-stats}; settings and $p$-values are as in Table~\ref{tab:main-results}, with the two copies of a cipher averaged for the test. Weighted key accuracy is as in Table~\ref{tab:full-metrics}.}
  \label{tab:artificial}
\end{table*}

\begin{figure*}[p]
  \centering
  \includegraphics[width=\textwidth]{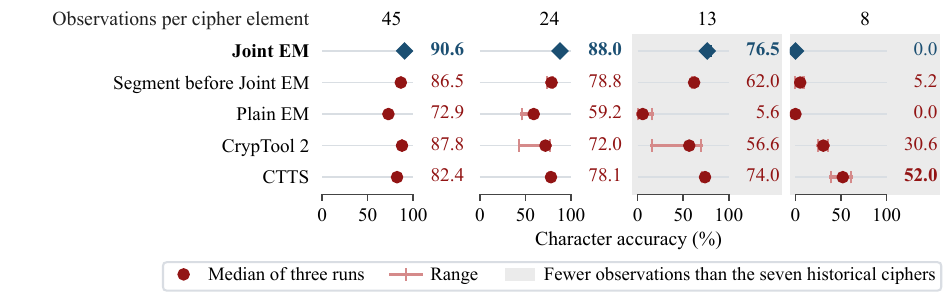}
  \caption{Character accuracy on one artificial cipher as homophony increases (Section~\ref{app:splits}). The text and its length stay the same, so each cipher element occurs less often (median on top). Joint EM's lead over Segment before Joint EM grows at first, until cipher elements become too rare. Settings are as in Table~\ref{tab:main-results}.}
  \label{fig:artificial}
\end{figure*}
}
\documentclass[11pt,a4paper]{article}
\usepackage{times,latexsym}
\usepackage{amsmath,amsfonts,amssymb}
\usepackage{mathtools}
\usepackage{booktabs}
\usepackage{array}
\usepackage{makecell}
\usepackage{graphicx}
\usepackage{placeins}
\usepackage{url}
\usepackage[T1]{fontenc}
\DeclareTextCompositeCommand{\'}{T1}{c}{{\fontfamily{qtm}\selectfont\char162}}
\DeclareTextCompositeCommand{\v}{T1}{c}{{\fontfamily{qtm}\selectfont\char163}}
\usepackage{xcolor}
\usepackage[normalem]{ulem}
\usepackage{tikz}
\definecolor{firebrick}{HTML}{B22222}
\definecolor{considerblue}{HTML}{1A5296}
\definecolor{rewritegreen}{HTML}{147A36}

\makeatletter
\newcommand{\setcaptype}[1]{\def\@captype{#1}}
\newcommand{\tightfloatpages}{%
  \setlength{\@fptop}{0pt}\setlength{\@fpsep}{14pt}\setlength{\@fpbot}{0pt plus 1fil}%
  \setlength{\@dblfptop}{0pt}\setlength{\@dblfpsep}{10pt}\setlength{\@dblfpbot}{0pt plus 1fil}%
}
\makeatother

\DeclareRobustCommand{\cipher}[1]{\hyperref[tab:archive-sources]{\textup{#1}}}

\newlength{\padwidest}
\newlength{\padused}
\newcommand{\padto}[2]{#2\settowidth{\padwidest}{#1}\settowidth{\padused}{#2}\hspace*{\dimexpr\padwidest-\padused\relax}}
\renewcommand{\dbltopfraction}{0.85}

\usepackage{algorithm}
\usepackage[noend]{algpseudocode}
\journalstyle
\usepackage[all]{hypcap}
\AddToHook{cmd/thebibliography/after}{%
  \interlinepenalty=10000\relax
  \setlength{\parskip}{0pt}%
  \setlength{\itemsep}{2pt plus 2pt minus 1pt}}
\hypersetup{%
  pdftitle={Unsupervised Joint Segmentation and Decipherment of Substitution Ciphers},%
  pdfauthor={\paperpdfauthor}%
}
\makeatletter
\renewcommand\floatc@ruled[2]{{\small{\@fs@cfont #1} #2\par}}
\makeatother
\algrenewcommand\alglinenumber[1]{\small #1:}
\algrenewcommand\algorithmiccomment[1]{\hfill$\triangleright$~#1}

\title{Unsupervised Joint Segmentation and%
  \texorpdfstring{\\}{ }Decipherment of Substitution Ciphers}
\author{\paperauthor}
\date{}

\begin{document}
\maketitle

\begin{abstract}
Historical archives preserve thousands of diplomatic and personal letters
written in substitution ciphers, and many remain unread.
Automated decipherment is hard when the ciphertext has no boundaries between
cipher elements.
It gets harder when one cipher element can stand for more than one letter,
several cipher elements can stand for the same letters (homophones), and
others stand for no letters at all (nulls and word breaks).
Existing tools generally expect segmented ciphertext.
We present an unsupervised method based on regularized
expectation--maximization (EM) that infers the boundaries and the key jointly,
using only the ciphertext and a general reference corpus in the candidate
language.
On seven unsegmented historical ciphers with known ground truth, our method on
average outperforms the existing methods we test.
When the ciphertext is segmented and each cipher element stands for just one
letter, existing tools can still lead.
On a previously undeciphered letter of Cosimo~I de'~Medici without a known key,
our method recovers passages of readable Italian that match historical accounts.
\abstractrelease
\end{abstract}

\section{Introduction}

Historical archives preserve thousands of diplomatic and private letters
written in \textbf{substitution ciphers}, in which a fixed key encodes
plaintext letters or short letter sequences as \textbf{cipher elements}
built from one or more written glyphs (such as digits).
For centuries, cracking these manuscripts has demanded painstaking work by
historians and cryptanalysts.
Computational decipherment offers a faster path, and modern solvers achieve
strong accuracy on well-known historical ciphers and many segmented archival
letters.
Yet automated decipherment becomes harder when common assumptions about how
the contents are encoded break down (such as known cipher element boundaries
in the ciphertext, single-letter plaintext mappings, and absent or manually
marked nulls), especially when several obstacles occur together.
Similar coupled obstacles also arise in ancient script decipherment
\citep{knight-yamada-1999-computational,luo-etal-2021-deciphering}, where
scripts often lack word segmentation and can mix signs for single sounds,
syllables, and whole words with unpronounced marks
\citep{nikolaev-etal-2024-classifier}.
Unlike undeciphered scripts, historical ciphers with published keys
or plaintexts let us evaluate unsupervised decipherment methods directly,
while also helping historians read undeciphered letters.

\subsection{Decipherment Obstacles}
\label{sec:obstacles}

Reading a substitution cipher as coherent plaintext may require simultaneously
handling the following obstacles, and which ones are present in the ciphertext
is not known in advance.
\begin{list}{\textbullet}{\setlength{\leftmargin}{1.3em}%
  \setlength{\topsep}{1pt}\setlength{\itemsep}{0pt}%
  \setlength{\parsep}{0pt}\setlength{\partopsep}{0pt}}
\item \textit{Segmentation:} dividing the ciphertext into \textbf{variable-length}
  cipher elements spanning one or more glyphs (such as digits).
\item \textit{Nulls and word breaks:} filtering meaningless cipher elements
  inserted into the ciphertext to hinder cryptanalysis, and recognizing cipher
  elements that mark the spaces between words.
\item \textit{Readings and homophony:} mapping each cipher element to one or
  more plaintext letters (\textbf{variable-length} plaintext
  readings), even when several cipher elements share a reading (homophony).
  Together with word breaks and nulls, this mapping is known as the
  cipher's \textbf{key}.
\end{list}

\begin{figure}[t]
  \centering
  \small
  \includegraphics[width=\columnwidth]{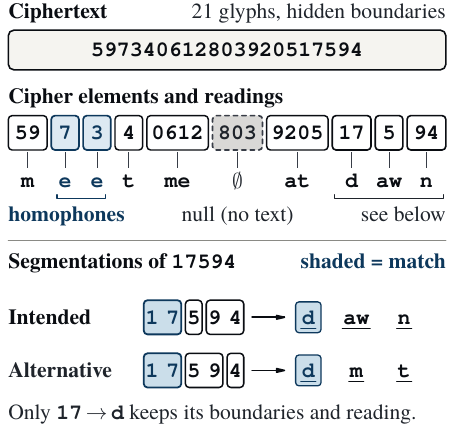}
  \caption{A hypothetical cipher encoding ``meet me at dawn''
    (\texttt{803} is a null; \texttt{7} and \texttt{3} are homophones
    for \texttt{e}) showing how different segmentations of the final
    digits (\texttt{17594}, expanded in the lower panel) lead to different
    plaintext readings (Section~\ref{sec:obstacles}). Automated
    decipherment requires longer ciphertexts
    (Section~\ref{sec:method-opt}).}
  \label{fig:cipher-strip}
\end{figure}

In an unsegmented manuscript, these decisions cannot be solved cleanly in
isolation.
A single short string of glyphs can admit multiple valid segmentations of the
ciphertext, each yielding a different plaintext reading
(Figure~\ref{fig:cipher-strip}).
Segmenting the ciphertext into cipher elements depends on knowing which
plaintext readings form coherent language, while learning the key depends on
knowing where each cipher element begins and ends.
A general automated decipherer should therefore infer boundaries and the key
jointly.
In practice, it should require only the raw ciphertext and a general reference
corpus in the candidate language.

Experts in historical ciphers describe a similar need.
For ciphers whose letters take cipher elements of different lengths as well as
homophones, \citet[pp.~527--528]{lasry-megyesi-kopal-2021-papal} recovered keys
only from a matching plaintext or a known key, and call such ciphers ``highly
secure even against modern computing and algorithms.''
\citet[p.~54]{desenclos-lasry-2024-digit} segmented one through ``lucky guesses and
trial-and-errors,'' and add that ``[a] generic algorithm to decompose contiguous
sequences of digits would be helpful in solving other similar challenging
cases.''

Within substitution ciphers, we take maximum lengths for cipher elements
(in glyphs) and their plaintext readings (in letters) as hyperparameters,
and we assume one intended reading per cipher element (a
letter, a frequent short letter sequence, a word break, or a null).
Polyphonic ciphers (where one cipher element takes several distinct readings)
and cipher elements that stand for rare names or places fall outside this
scope.

\subsection{Our Contributions}
\label{sec:intro-overview}

\noindent\textbf{Joint Unsupervised Decipherment.}
Building on the noisy-channel expectation--maximization (EM) framework of
\citet{knight-yamada-1999-computational} and
\citet{knight-etal-2006-unsupervised}, we formulate one model that jointly
infers cipher element boundaries, variable-length readings, homophones, word
breaks, and nulls from raw ciphertext and reference text alone. Joint
inference lets competing readings revise boundaries across the ciphertext.

\noindent\textbf{Shaping the Search Landscape.}
Because plain EM can assign different readings to the same cipher element,
form overly long cipher elements, and settle in poor local optima across this
vast search space, we add two mechanisms (Section~\ref{sec:method-penalties}):
\begin{list}{\textbullet}{\setlength{\leftmargin}{1.3em}%
  \setlength{\topsep}{1pt}\setlength{\itemsep}{0pt}%
  \setlength{\parsep}{0pt}\setlength{\partopsep}{0pt}}
\item \textit{Consistency penalty:} Encourages one consistent reading per
  cipher element while still allowing homophony.
\item \textit{Cipher element length penalty:} On unsegmented text, penalizes
  longer cipher elements while the model rewards recurring ones, so that long
  elements survive only if they recur often enough.
\end{list}

\noindent\textbf{Evaluation and Findings.}
We evaluate joint EM and existing solvers on real historical ciphers in two
groups:
\begin{list}{\textbullet}{\setlength{\leftmargin}{1.3em}%
  \setlength{\topsep}{1pt}\setlength{\itemsep}{0pt}%
  \setlength{\parsep}{0pt}\setlength{\partopsep}{0pt}}
\item \textit{Unsegmented ciphers:} Enciphered European diplomatic letters
  (16th--18th centuries) where multiple obstacles occur together, matching the
  regime joint EM is designed for. Here, on average, joint EM outperforms each
  existing solver, even when these solvers are given their strongest
  segmentation and, where supported, higher-order language models; it also
  outperforms our own variant with the segmentation fixed in advance,
  isolating the effect of joint inference (Section~\ref{sec:known}).
\item \textit{Segmented ciphers:} Classic benchmarks where cipher element
  boundaries are already supplied and fewer obstacles combine. Existing tools
  can still lead on single-letter ciphers
  (\cipher{Zodiac-408} and \cipher{Borg}), while joint EM leads on the one
  benchmark with word breaks and multi-letter readings (\cipher{Copiale}).
\end{list}

On a previously undeciphered letter of \cipher{Cosimo~I} de'~Medici without a known key
or plaintext, joint EM also recovers legible Italian passages corroborated by
contemporary historical accounts.

\section{Related Work}
\label{sec:related}

Unsupervised computational decipherment of both ancient scripts and historical
ciphers grew out of the noisy-channel EM framework of
\citet{knight-yamada-1999-computational} and
\citet{knight-etal-2006-unsupervised} (for a recent survey on ancient scripts, see
\citealp{braovic-etal-2024-review}).
Early work demonstrated this framework on known scripts treated as unknown,
inferring phonetic readings for Japanese kana
\citep{knight-yamada-1999-computational}, substitution keys, and character
boundaries inside Hindi words \citep{knight-etal-2006-unsupervised}.

\noindent\textbf{Scripts and ciphers with supplied boundaries.}
Most computational decipherment methods across ancient scripts and historical
ciphers assume the ciphertext is already segmented and cannot discover nulls
automatically.
Later work expanded to Bayesian inference
\citep{snyder-etal-2010-statistical,ravi-knight-2011-bayesian}, many parallel
random starts for EM \citep{berg-kirkpatrick-klein-2013-decipherment}, beam
search (exploring only the top partial keys,
\citealp{nuhn-etal-2014-homophonic}), and simulated annealing (iteratively
swapping key assignments in search of a plaintext that is more likely under a language model (LM),
\citealp{kopal-2019-homophonic,lasry-2026-ctts}).
\citet{hauer-kondrak-2016-decoding} identify the language, decode cipher
elements, and unscramble words in separate stages.

Neural methods followed the same lineage, matching segmented ancient words to
known cognates \citep{luo-etal-2019-neural}, scoring candidate plaintexts with
neural LMs \citep{kambhatla-etal-2018-neural,chu-etal-2020-dictionary}, or
training on synthetic ciphertext--plaintext pairs
\citep{aldarrab-may-2021-seq2seq,kambhatla-etal-2023-regression,bruton-etal-2026-lstm}.
None of these neural solvers jointly handle hidden boundaries, nulls, and
variable-length readings. \citet{kambhatla-etal-2018-neural,kambhatla-etal-2023-regression} solve real
homophonic ciphers when the boundaries are supplied and each symbol stands for
one letter, but we found no public code or trained models to test on our ciphers.
Large language models can also coordinate classical tools for a human analyst
\citep{kopal-megyesi-2026-descrypttool}.

In ancient script decipherment, \citet{luo-etal-2021-deciphering} handle
unsegmented inscriptions directly, jointly learning word boundaries and cognate
alignments without assuming which known language is related.
Automated solvers for historical ciphers, by contrast, generally separate
segmentation from key search rather than inferring both jointly.

\noindent\textbf{Toward real archival ciphers.}
The DECRYPT and later \mbox{DESCRYPT} projects support archival research
\citep{megyesi-etal-2020-decrypt,megyesi-etal-2025-descrypt}.
\citet{yin-etal-2019-manuscript} cut manuscript images into glyphs, then transcribe and decipher them in one step, while \citet{aldarrab-may-2022-segmenting} introduce
unsupervised segmentation for numerical substitution ciphers without a key,
treating segmentation separately from key recovery.
We use their segmentation approach for the other solvers in
Section~\ref{sec:experiments}.

\citet[pp.~497--498, 527--528]{lasry-megyesi-kopal-2021-papal} tested
automatic segmentation and recovered homophones by simulated annealing on
Vatican (papal) ciphers whose regular cipher elements span a fixed number of
digits.
Subsequent work paired custom heuristics with expert analysis on Mary Stuart's
letters \citep{lasry-etal-2023-mary}, syllabic ciphers
\citep{lasry-2024-syllabic}, and an early French digit cipher
\citep{desenclos-lasry-2024-digit}.
\citet{megyesi-etal-2023-historical-lms} show how strongly historical period
mismatch in the language model hampers recovery.

\noindent\textbf{Estimating correctness without ground truth.}
\citet{berg-kirkpatrick-klein-2013-decipherment} select among thousands of
parallel random starts by model score on the whole ciphertext, though the key
with the highest score is not always the right one.
Statistical patterns alone cannot always distinguish language from gibberish
\citep{sproat-2014-statistical,gaskell-bowern-2022-gibberish}.
Verifying decipherments without a surviving key is especially difficult on
short ciphertexts \citep{shapiro-2026-authentication}, motivating tests on
ciphers with known solutions \citep{zhang-sheng-2026-calibrated} and independent historical
corroboration.

\section{Method}
\label{sec:method}

In an unsegmented cipher, segmentation and key recovery depend on each other:
the five glyphs \texttt{17594} in Figure~\ref{fig:cipher-strip} read
\emph{dawn} as \texttt{17|5|94}, but \emph{dmt} as \texttt{17|59|4}.
Extending the noisy-channel framework of
\citet{knight-yamada-1999-computational} and
\citet{knight-etal-2006-unsupervised}, we use EM
\citep{dempster-etal-1977-em} to weigh competing segmentations and readings
jointly.
Section~\ref{sec:method-model} defines this model,
Section~\ref{sec:method-penalties} adds our consistency and cipher element
length penalties, and Section~\ref{sec:method-opt} presents the objective and
fast optimization.

\subsection{Noisy-Channel Model}
\label{sec:method-model}

\noindent\textbf{Problem Setting.}
The solver takes raw ciphertext, a reference corpus in the candidate language,
maximum lengths for cipher elements ($K_c$ glyphs) and plaintext readings ($K_p$ letters), and any supplied
boundaries.
It learns the substitution key without supervision, together with
\emph{prevalence parameters}: how often longer readings, marked word breaks,
nulls (inside and between words), and ignored glyphs occur.
Neither the segmentation nor the assignment of each cipher element is observed,
so the model infers both jointly from the ciphertext and the language model.

\noindent\textbf{Generative Model.}
Let $\mathcal S(x)$ be the set of possible segmentations of a ciphertext
passage $x$ into cipher elements.
Each segmentation $\mathbf e=(e_1,\ldots,e_m)$ consists of $m$ cipher
elements, and each position $i$ pairs its cipher element $e_i$ with an
assignment $u_i$: either a key assignment (a plaintext reading, a marked word break, or a null) from an inventory $\mathcal U$, or an instruction to
ignore an erroneous glyph.
For each assignment $u\in\mathcal U$, the key defines a probability
distribution $\theta(e\mid u)$ over cipher elements (in
Figure~\ref{fig:cipher-strip}, $\theta(\mathtt{5}\mid\mathit{aw})$ is the
probability of writing \texttt{5} for \emph{aw}).

Together with the prevalence parameters, the LM assigns
probability $P_{\mathrm{LM}}(\mathbf u)$ to the assignment sequence
$\mathbf u=(u_1,\ldots,u_m)$.
Given the key and the assignments, the channel emits the cipher elements
independently.
For a given key and prevalence parameters, the total probability of generating
passage $x$ is therefore
\begin{equation}
  Z_\theta(x)=
  \sum_{\mathbf e\in\mathcal S(x)}\sum_{\mathbf u}
  P_{\mathrm{LM}}(\mathbf u)\prod_{i=1}^{m}\theta(e_i\mid u_i),
  \label{eq:channel}
\end{equation}
where $x$ ends on a cipher element boundary.
Rather than enumerating exponentially many segmentations, we compute
Eq.~\eqref{eq:channel} and the expected counts needed for each EM update
exactly via forward--backward dynamic programming
\citep{ostendorf-etal-1996-segment}.

\noindent\textbf{The Substitution Key.}
During EM, the key $\theta$ is represented as a matrix of probabilities mapping
between candidate cipher elements and the assignment inventory $\mathcal U$.
To keep this matrix compact, the candidate cipher elements come from recurring
substrings of the ciphertext (up to $K_c$ glyphs, or the observed tokens when
boundaries are supplied), and $\mathcal U$ holds all the single letters and the
most frequent short letter sequences and words from the reference corpus (up to
$K_p$ letters), along with marked word breaks and nulls.
This matrix $\theta$ is what EM updates step by step at every iteration,
starting from random weights and sharpening onto the surviving cipher elements
and their readings.

\noindent\textbf{Language Model.}
The language model supplies $P_{\mathrm{LM}}(\mathbf u)$, guiding EM toward
plausible plaintexts and steering each update of the substitution key $\theta$.
We train a character 3-gram LM on reference text in the candidate language.
Computing Eq.~\eqref{eq:channel} exactly using dynamic programming stays tractable because a 3-gram LM lets us reuse work
across all paths that end in the same two letters.\footnote{With higher-order
  $n$-grams, the number of endings to track grows exponentially in $n$, quickly
  making exact dynamic programming intractable. Neural LMs do not share state
  across paths at all and require fresh inference for each candidate
  plaintext. We therefore use a 3-gram LM inside EM and leave neural scoring
  to future work.}
Because the LM scores plaintext one letter at a time (scoring \emph{me} in
Figure~\ref{fig:cipher-strip} as \emph{m} followed by \emph{e}), the same reuse works for multi-letter
readings in $\mathcal U$.

\noindent\textbf{Word Breaks, Nulls, and Errors.}
Inside $\mathcal U$, marked word breaks (\texttt{\_}) advance the LM across a
space, whereas nulls ($\emptyset$, producing zero plaintext letters) leave the
LM context unchanged.
In Figure~\ref{fig:cipher-strip}, the null \texttt{803} contributes no
letters, so \emph{at} follows \emph{meet me} directly.
The LM probability $P_{\mathrm{LM}}(\mathbf u)$ also sums over unmarked spaces
between words.
To tolerate errors in the ciphertext, the model can also skip a single
erroneous glyph (\texttt{\#}; Appendix~\ref{app:model-settings}), so the LM
reads straight through it without adding the glyph to the key or treating it as
a null.

\begin{algorithm*}[t]
  \caption{Joint EM decipherment}
  \label{alg:joint-em}
  {\small
  \begin{algorithmic}[1]
    \Require Ciphertext, reference text, maximum lengths ($K_c, K_p$), any supplied boundaries, $R$ starts and $T$ updates
    \State Build the character 3-gram LM and assignment inventory $\mathcal U$. Set entry costs $\sigma_e$ (Eq.~\eqref{eq:sigma}).
    \For{each of $R$ starts in parallel}
      \State Initialize key $\theta$ and prevalence parameters. Set local penalties $d=0$ (Section~\ref{sec:method-opt}).
      \For{each of $T$ updates}
        \State Run forward--backward with local penalties $d$.
        \State Perform one partial update on $d$ (moving partway toward a better valid split).
        \State Recompute forward--backward expected counts under the updated $d$.
        \State Update key $\theta$ and the prevalence parameters for marked word breaks, nulls, and ignored glyphs.
        \State Update the prevalence parameters for longer readings (five steps).
      \EndFor
      \State Refine $d$ (four steps). Compute $L(d)$ and $H(d)$.
    \EndFor
    \State Select the start with the highest fitting score $L(d)$.
    \State Run Viterbi decoding ($d=0$) and assign each cipher element its most frequent decoded reading.
  \end{algorithmic}}
\end{algorithm*}

\subsection{Consistency and Length Penalties}
\label{sec:method-penalties}

\noindent\textbf{Consistency Penalty.}
Following \citet{knight-yamada-1999-computational} and
\citet{knight-etal-2006-unsupervised}, we search for a discrete key by
allowing the emission probabilities $\theta(e\mid u)$ (i.e., the key
probabilities) to vary continuously during EM.
In Eq.~\eqref{eq:channel}, however, several assignments $u$ can emit the same
cipher element $e$, so plain EM can assign different readings to the same
cipher element across occurrences.
For each fitting passage $x_r$, normalizing the probabilities in
Eq.~\eqref{eq:channel} gives a distribution over its segmentations and
assignments; multiplying across passages yields the current key's posterior
$P$.
To discourage inconsistent readings, we use posterior regularization
\citep{graca-etal-2009-posterior,ganchev-etal-2010-posterior}, replacing $P$
during each update with a regularized distribution $Q$ over the same
segmentations and assignments.
Adapting the $\ell_1/\ell_\infty$ posterior-sparsity penalty of
\citet{graca-etal-2009-posterior} to variable-length cipher elements, our
consistency penalty charges each distinct cipher element $e$ an entry cost
$\sigma_e$ (Eq.~\eqref{eq:sigma}) for each distinct assignment $u\in\mathcal U$
that it uses anywhere in the fitting passages:
\begin{equation}
  \begin{aligned}
    k_e(Q) &= \sum_{u\in\mathcal U}\max_{o\in\mathcal O_e} q_o(u), \\
    \mathcal R(Q) &= \sum_e \sigma_e\, k_e(Q).
  \end{aligned}
  \label{eq:consistency}
\end{equation}
Here $\mathcal O_e$ is the set of all glyph spans matching cipher element $e$,
and $q_o(u)$ is the probability (calculated from $Q$ by marginalization) that
span $o$ is segmented as $e$ and assigned $u$.
If each occurrence of $e$ commits to one definite reading, the maximum is $1$
whenever $e$ receives assignment $u$ at least once and $0$ otherwise, so
$k_e(Q)$ counts the distinct key entries $e$ uses across the text regardless of
how often $e$ repeats.
With soft probabilities, if every occurrence of \texttt{5} reads \emph{aw},
then $k_{\mathtt 5}(Q)=1$ (costing $\sigma_{\mathtt 5}$); if one reads
\emph{aw} and another reads \emph{ow}, then $k_{\mathtt 5}(Q)=2$ (costing
$2\sigma_{\mathtt 5}$); and if both split evenly between \emph{aw} and
\emph{ow}, the two maxima still give $k_{\mathtt 5}(Q)=1$, encouraging
agreement without forcing premature hard decisions.
Homophony costs nothing extra: \texttt{7} and \texttt{3} in
Figure~\ref{fig:cipher-strip} are distinct cipher elements, so each pays once
for reading \emph{e}.

\noindent\textbf{Cipher Element Length Penalty.}
To put the penalty in the same units (nats) as the log-likelihood objective, we
set $\sigma_e$ by the minimum description length (MDL) principle: each key
entry pays the amount of information needed to specify it.
With hidden boundaries, plain EM can overfit by forming overly long cipher
elements (for example, merging \texttt{7|3|4} into \texttt{734} in
Figure~\ref{fig:cipher-strip}).
Because Eq.~\eqref{eq:channel} scores each cipher element
with one emission step rather than scoring each glyph separately, merging
adjacent glyphs into longer chunks can inflate likelihood even when they do not
belong together; moreover, the
number of possible cipher elements grows exponentially with length (10
one-digit combinations versus 10,000 four-digit ones).
We therefore add a length charge to the cost of choosing an assignment:
\begin{equation}
  \sigma_e=\ln|\mathcal U|+\mathbb{I}[|e|>1]\,|e|\,H_1.
  \label{eq:sigma}
\end{equation}
The first term prices the choice of an assignment from $\mathcal U$.
In the second term, $|e|$ is the length of cipher element $e$ in glyphs, and
$H_1$ is the entropy of the fitting ciphertext per glyph (computed over
individual glyphs).
With supplied boundaries, the cipher elements are given, so only the first
term applies, as it always does for single glyphs.
We charge $\sigma_e$ at most once per distinct key entry, not per occurrence.
On unsegmented text, this creates a balance: the penalty charges more for
longer cipher elements, while the objective rewards recurring ones.
Only cipher elements whose recurring gain outweighs their one-time cost
survive (such as \texttt{0612} in Figure~\ref{fig:cipher-strip}), whereas rare
accidental merges (such as \texttt{734}) fall away, letting the ciphertext's
variable-length cipher elements emerge naturally.

\subsection{Objective and Optimization}
\label{sec:method-opt}

\noindent\textbf{Penalized Objective.}
In Figure~\ref{fig:cipher-strip}, \texttt{5} could read \emph{ow} in
\emph{down} if we looked only at the last word, while other occurrences in a
longer ciphertext favor \emph{aw}.
We want a key that explains the ciphertext well without relying on inconsistent
readings across passages.
We therefore subtract a penalty from the ciphertext log-likelihood, choosing a
distribution $Q$ that minimizes the consistency penalty $\mathcal R(Q)$ without
straying far from the current key's posterior $P$:
\begin{equation}
  \hspace{-7.5pt}\text{\small$\displaystyle
    J\,{=}\overbrace{\sum_r\ln Z_\theta(x_r)}^{\mathclap{\text{\footnotesize ciphertext log-likelihood}}}
    -\min_Q\bigl\{
      \underbrace{D_{\mathrm{KL}}(Q\Vert P)}_{\mathclap{\substack{\text{\footnotesize divergence}\\\text{\footnotesize from $P$}}}}
      +\underbrace{\mathcal R(Q)}_{\mathclap{\substack{\text{\footnotesize consistency}\\\text{\footnotesize penalty}}}}
    \bigr\}.$}
  \label{eq:objective}
\end{equation}
In this way, $J$ rewards keys that fit the passages well while keeping readings
consistent.
At each EM iteration, we approximate the minimizing $Q$ and use it to update the
key $\theta$ toward a higher $J$.

\noindent\textbf{Fast Approximation and Bounds.}
Solving the inner minimization in Eq.~\eqref{eq:objective} is incompatible with
dynamic programming because the maximum in Eq.~\eqref{eq:consistency} links
every possible occurrence of a cipher element across the ciphertext (the
penalty at one position depends on what the same cipher element does elsewhere).
To make the penalty local, we split each entry cost $\sigma_e$
(Eq.~\eqref{eq:sigma}) across the possible occurrences of cipher element $e$
(for each assignment $u$) as local penalties $d_o(u)\ge 0$ summing to at most
$\sigma_e$.
For instance, a 6-nat cost can be split as 2~nats on each of three possible
occurrences of \texttt{5} in Figure~\ref{fig:cipher-strip}.
Replacing $\mathcal R(Q)$ in Eq.~\eqref{eq:objective} with these local
penalties lets forward--backward dynamic programming compute the optimal
distribution $Q_d$ in one pass (Appendix~\ref{app:regularization}).
Finding the optimal split $d$ at every EM step would require a nested
optimization inside each EM iteration \citep{ganchev-etal-2010-posterior}.
Instead, joint EM performs one partial update on $d$ per EM iteration (moving
$d$ partway toward a better valid split; Algorithm~\ref{alg:joint-em},
Appendix~\ref{app:regularization}), keeping GPU inference fast enough to
explore many random starts.
Joint EM is thus approximate posterior-regularized EM, so $J$ need not rise
monotonically at every step as in standard EM.

Even without finding the optimal split $d$, any valid split bounds the true
objective $J$ from both sides.
Because the local penalties for each pair $(e,u)$ are nonnegative and sum to at
most $\sigma_e$, they never exceed the exact penalty $\mathcal R(Q)$;
subtracting this smaller cost gives an upper bound $H(d)$ on $J$.
Conversely, evaluating the bracketed term in Eq.~\eqref{eq:objective} at $Q_d$
gives a value at least as large as the minimum over all $Q$; subtracting it
gives a lower bound $L(d)$ on $J$:
\begin{equation}
  L(d)\le J\le H(d).
  \label{eq:bounds}
\end{equation}
Once fitting ends, a few refinement steps on $d$ shrink the gap $H(d)-L(d)$
before we compare starts.
We rank starts by the lower bound $L(d)$ (our \textbf{fitting score}) so an
imperfect split can never inflate a key's score.

\begin{figure}[t]
  \centering
  \small
  \includegraphics[width=\columnwidth]{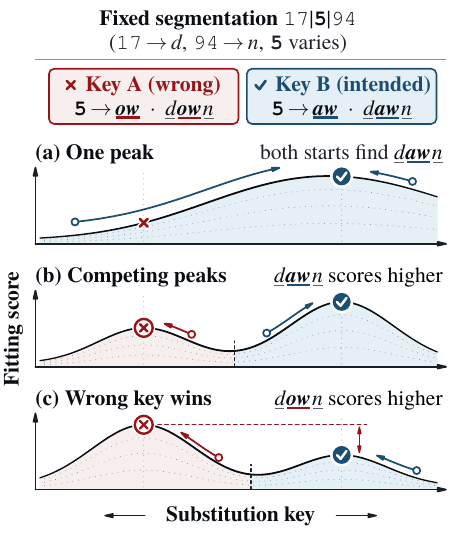}
  \caption{Schematic search landscapes (Section~\ref{sec:method}).
    For the segmentation \texttt{17|5|94} in Figure~\ref{fig:cipher-strip},
    key A reads \texttt{5} as \emph{ow} in \emph{down} and key B as
    \emph{aw} in \emph{dawn}. Height shows the fitting score.
    Dots and arrows trace EM updates toward the circled peaks.}
  \label{fig:em-landscape}
\end{figure}

\noindent\textbf{Search Landscape.}
Even with both penalties, competing local maxima remain (sketched in
Figure~\ref{fig:em-landscape}).
Running many independent random starts raises the chance of landing in the
right basin.
A wrong key can still outscore the intended key, especially on very short
ciphertexts or with a weak or mismatched LM.
EM can then drift away even from a good initialization.

\noindent\textbf{Selection and Decoding.}
Once all starts finish, we take the start with the highest fitting score
$L(d)$ and run Viterbi decoding without local penalties ($d=0$) to segment the
ciphertext and decode its plaintext.
Each cipher element's most frequent decoded reading on the fitting ciphertext
becomes its discrete key entry and its final reading.
Appendices~\ref{app:inference}--\ref{app:optimization} provide the full model
equations, the local penalty update, and the replication settings.

\section{Experimental Setup}
\label{sec:experiments}

Our evaluation tests whether joint EM recovers real historical substitution
keys across five European languages, including when multiple decipherment obstacles
interact (segmentation, nulls and word breaks, homophony, and variable-length
readings; Section~\ref{sec:obstacles}).

\noindent\textbf{Unsegmented Ciphers.}
Our primary testbed consists of seven unsegmented diplomatic archives
with published keys and plaintexts (five Italian and two
French; Table~\ref{tab:archive-sources}).
We chose them because they combine hidden boundaries with different mixes of homophones,
nulls, word breaks, and multi-letter readings (Table~\ref{tab:cipher-stats}).
Five of the seven use homophones.

\noindent\textbf{Segmented Ciphers.}
To compare directly against prior solvers when cipher element boundaries are
already supplied, we evaluate on three classic historical benchmarks with
published plaintexts in English, Latin \citep{aldarrab-2017-manuscripts}, and German \citep{knight-etal-2011-copiale}.

\noindent\textbf{Baselines.}
We compare joint EM against three existing methods and one variant of our own,
all run on pre-segmented text (Table~\ref{tab:method-capabilities}):
\begin{list}{\textbullet}{\setlength{\leftmargin}{1.3em}%
  \setlength{\topsep}{1pt}\setlength{\itemsep}{0pt}%
  \setlength{\parsep}{0pt}\setlength{\partopsep}{0pt}}
\item \emph{Segment before Joint EM}: our own regularized
  EM (with consistency penalty, variable-length readings, nulls, and word
  breaks) run on fixed pre-segmented input, isolating the effect of joint
  boundary inference.
\item \emph{Plain EM} \citep{knight-yamada-1999-computational,knight-etal-2006-unsupervised,berg-kirkpatrick-klein-2013-decipherment}:
  standard noisy-channel EM without our consistency penalty, cipher element
  length penalty, nulls, word breaks, or ignored glyphs
  (Section~\ref{sec:method-penalties}).
\item \emph{CrypTool~2} \citep{kopal-2019-homophonic} and \emph{CTTS}
  (CrypTool Transcriber and Solver; \citealp{lasry-2026-ctts}): two leading
  simulated-annealing solvers.
\end{list}
For unsegmented ciphers, we cut each ciphertext with three unsupervised rules: SentencePiece Unigram
\citep{kudo-2018-subword}, fixed two-glyph pairing, and width-two Unigram
\citep{aldarrab-may-2022-segmenting}. We run each baseline on each
segmentation.

\noindent\textbf{Evaluation Metric.}
We report \textbf{character accuracy} ($1-{}$character error rate, in \%): how
closely the deciphered letters match the gold plaintext, ignoring spaces and
spelling variants (\texttt{v/u}, \texttt{j/i}).\footnote{Where possible, we measure accuracy on held-out text; otherwise, we use the fitted text (Appendix~\ref{app:metrics}). Tables~\ref{tab:baseline-breakdown}--\ref{tab:ceilings} report run ranges and other metrics.}

\noindent\textbf{Settings and Fair Comparison.}
Every solver receives the same ciphertext and reference text (Table~\ref{tab:app-corpora}), starts
from random keys, and has a fixed search budget (Appendix~\ref{app:settings}).
We report the median of three independent runs.

\emph{Best settings for the baselines.}
For each unsegmented cipher, we report the segmentation that gives each baseline
its highest accuracy against the gold plaintext. CrypTool~2 and CTTS also get
their best LM order. An analyst could not make these choices before solving the
cipher, so they favor the baselines.

\emph{Fixed settings for joint EM.}
We limit readings to four letters and, when boundaries
are hidden, cipher elements to four glyphs (the maximum lengths $K_p$ and $K_c$
in Section~\ref{sec:method-model}). These limits keep computation tractable; in theory, the model supports larger ones. Plain EM and Segment before Joint EM share the same
LM, limits, and search budget.
Unlike the baselines, joint EM uses a single setup, with no tuning specific to
the target ciphertext. Its two penalties have no weights to tune: the MDL
principle sets their costs (Section~\ref{sec:method-penalties}).

\begin{table*}[t]
  \centering
  \footnotesize
  \setlength{\tabcolsep}{1.4pt}
  \renewcommand{\arraystretch}{0.98}
  \begin{tabular*}{\textwidth}{@{\extracolsep{\fill}}lccccc@{}}
    \toprule
    \textbf{Capability or feature} & \textbf{Joint EM} & \textbf{Seg.\ bef.\ Joint EM} & \textbf{Plain EM} & \textbf{CrypTool~2} & \textbf{CTTS} \\
    \midrule
    Revises boundaries during EM fit & \textbf{Yes (length penalty)} & No (fixed) & No (fixed) & No (fixed) & No (fixed) \\
    One reading per cipher element & \textbf{Consistency penalty} & Consistency penalty & Unconstrained & Discrete key & Discrete key \\
    Letters per plaintext reading & 1--4 & 1--4 & 1--4 & 1 & 1 \\
    Homophones per letter & No cap & No cap & No cap & Varies & Up to 7 \\
    Nulls and word breaks & \textbf{Learned} & Learned & No & Nulls (optional) & Nulls (manual) \\
    Ignores erroneous glyphs (\texttt{\#}) & \textbf{Learned} & No & No & No & No \\
    Search algorithm & Regularized EM & Regularized EM & Plain EM & Sim.\ annealing & Sim.\ annealing \\
    Language model & Fixed 3-gram & Fixed 3-gram & Fixed 3-gram & 3--5-gram (best) & 4--6-gram (best) \\
    \bottomrule
  \end{tabular*}
  \caption{Capabilities of each evaluated solver and baseline (Section~\ref{sec:experiments}).}
  \label{tab:method-capabilities}
\end{table*}

\begin{table*}[t]
  \centering
  \footnotesize
  \setlength{\tabcolsep}{2pt}
  \renewcommand{\arraystretch}{0.98}
  \begin{tabular*}{\textwidth}{@{\extracolsep{\fill}}llrrrrrr@{}}
    \toprule
    & \multicolumn{2}{r}{\textbf{Fixed settings}} & \multicolumn{4}{c}{\textbf{Best settings, chosen with gold plaintext}} & \textbf{Theoretical maximum} \\
    \cmidrule(lr){4-7}
    \textbf{Cipher} & \textbf{Language} &
    \textbf{Joint EM} & \textbf{Seg.\ bef.\ Joint EM} &
    \textbf{Plain EM} & \textbf{CrypTool~2}$^\P$ & \textbf{CTTS}$^\P$ &
    \textbf{with true key$^*$} \\
    \midrule
    \multicolumn{8}{@{}l}{\textbf{Unsegmented ciphers} \quad (Character accuracy, \%)} \\
    \cipher{Ceva} & Italian & \textbf{65.9} & 47.7 & 18.4 & 46.2 & 38.6 & 88.6 \\
    \cipher{Nunzio} & Italian & \textbf{75.4} & 58.0 & 17.8 & 27.8 & 36.4 & 89.7 \\
    \cipher{Farnese} & Italian & \textbf{70.0} & 55.9 & 43.3 & 22.8 & 58.2 & 100.0 \\
    \cipher{Acciaiuoli} & Italian & \textbf{69.6} & 51.2 & 43.5 & 51.9 & 55.1 & 100.0 \\
    \cipher{Bagno}$^\dagger$ & Italian & \textbf{65.5} & 53.6 & 50.2 & 30.0 & 59.5 & 85.4 \\
    \addlinespace[2pt]
    \cipher{L'Abb\'e}$^\dagger$ & French & \textbf{82.0} & 70.3 & 41.7 & 29.3 & 78.8 & 100.0 \\
    \cipher{Kauderbach} & French & 54.0 & \textbf{62.9} & 40.9 & 29.7 & 56.5 & 100.0 \\
    \addlinespace[2pt]
    \emph{Average} &  & \textbf{68.9} & 57.1 & 36.5 & 34.0 & 54.7 & 94.8 \\
    \emph{$p$-value} &  &  & 0.031 & 0.016 & 0.016 & 0.031 &  \\
    \midrule
    \multicolumn{8}{@{}l}{\textbf{Segmented ciphers}$^\S$ \quad (Character accuracy, \%)} \\
    \cipher{Zodiac-408} & English & 34.3 & -- & 1.5 & 30.9 & \textbf{90.9} & -- \\
    \cipher{Zodiac-408} ($K_p=1$)$^{\ddagger}$ & English & 86.5 & -- & 20.1\rlap{$^\Vert$} & 30.9 & \textbf{90.9} & -- \\
    \cipher{Borg} & Latin & 95.8 & -- & 95.6 & 30.5 & \textbf{97.0} & -- \\
    \cipher{Copiale} & German & \textbf{92.6} & -- & 39.3 & 47.0 & 70.9 & -- \\
    \bottomrule
  \end{tabular*}
  \par\vspace{3pt}
  \begin{minipage}{\textwidth}\footnotesize
    $^*$~Assumes correct segmentation and no errors in the ciphertext; readings longer than four letters stay blank.\\
    $^\dagger$~Letters have homophones and cipher elements of different lengths (Section~\ref{sec:obstacles}).\\
    $^\ddagger$~The same cipher with readings limited to one letter, which CrypTool~2 and CTTS always assume.\\
    $^\S$~Boundaries are given, so Segment before Joint EM is the same as joint EM.\\
    $^\P$~Same LM text as the EM methods, for a fair comparison. Table~\ref{tab:own-data} also shows each tool's best results with its own LM.\\
    $^\Vert$~Plain EM reaches about 90\% with smoothing and an LM that favors the Zodiac killer's other letters (Section~\ref{sec:classics}, Table~\ref{tab:zodiac-lm}).
  \end{minipage}
  \caption{Character accuracy (\%), median of three runs. The $p$-values compare joint EM with each method (two-sided exact paired permutation tests).}
  \label{tab:main-results}
\end{table*}

\section{Results}
\label{sec:results}

\subsection{Unsegmented Historical Ciphers}
\label{sec:known}

Joint EM beats all three existing methods on six of the seven unsegmented ciphers (Table~\ref{tab:main-results}) and recovers more of the key on all seven (Table~\ref{tab:full-metrics}).
It does so at a disadvantage: its settings are fixed for all seven, while theirs are the best for each cipher, chosen with the gold plaintext.
On average, it leads plain EM and CrypTool~2 by more than 30 points, and CTTS by 14; each lead is significant in a two-sided test.\footnote{On average, joint EM also leads the best of the three per cipher, chosen with the gold plaintext ($p = 0.031$).}
Seven ciphers is a small sample, however, so these results may not hold for every cipher.\footnote{To confirm these results, we also test 14 artificial ciphers closely modeled on these seven (Appendix~\ref{app:splits}), because those of HistCiph \citep{bruton-etal-2026-histciph} have only single-letter readings. Joint EM again beats all three on average. Its lead over Segment before Joint EM is narrower in character accuracy ($p = 0.078$) but holds in weighted key accuracy (Table~\ref{tab:artificial}).}
Joint EM also passes 40\% accuracy on all seven, which is ``most often enough'' for an analyst to finish a syllabic cipher \citep[p.~179]{lasry-2024-syllabic}; none of the three existing methods does.
This fits its design: joint EM finds boundaries, readings, nulls, and word breaks together.
Every baseline commits to one segmentation first, gets fewer boundaries right overall (Table~\ref{tab:by-length}), and cannot repair a wrong one, which can spoil the readings on both sides.
It also beats our own variant, Segment before Joint EM, on six of the seven, by 12 points on average, isolating the effect of joint inference.

The one exception is \cipher{Kauderbach}, where Segment before Joint EM and CTTS beat joint EM.
Almost all of its cipher elements have the same length (two glyphs), so automatic segmentation works well and leaves joint inference little to gain.

Joint EM's remaining errors have three main sources: rare cipher elements, which give EM little evidence; local segmentation mistakes; and long readings, including whole-word codes, many of which exceed our four-letter limit (Tables~\ref{tab:cipher-stats}, \ref{tab:full-metrics}, and~\ref{tab:by-length}). On \cipher{Ceva}, even knowing the true key helps joint EM only a little, because it must still segment the ciphertext and deal with whole-word codes.\footnote{With the key (excluding whole-word codes; Section~\ref{sec:limitations}), accuracy rises from 66\% to 70\%. The maximum in Table~\ref{tab:main-results} is higher, as it assumes no segmentation or transcription errors and loses only whole-word codes longer than four letters.}

\begin{figure*}[t]
  \centering
  \small
  \renewcommand{\arraystretch}{0.94}
  \renewcommand{\ttdefault}{cmtt}
  \newcommand{\wblk}[3]{%
    \sbox0{\texttt{#2}}%
    \begin{minipage}[t]{\wd0}%
      \centering\baselineskip=9.5pt%
      \setlength{\fboxsep}{0pt}%
      \colorbox{#1}{\makebox[\wd0][c]{\ttfamily\color{black!68}\rule[-1.4pt]{0pt}{8.4pt}#2}}\par\vspace{0.8pt}%
      \makebox[\wd0][c]{\ttfamily\color{black}\rule[-2pt]{0pt}{8.4pt}#3}%
    \end{minipage}%
  }%
  \newcommand{\wa}[2]{\wblk{white}{#1}{#2}}%
  \newcommand{\wb}[2]{\wblk{black!10}{#1}{#2}}%
  \newcommand{\wgap}{\wblk{white}{\ /\ }{\ /\ }}%
  \begin{tabular*}{\textwidth}{@{\extracolsep{\fill}}lp{0.85\textwidth}@{}}
    \toprule
    \textbf{Row} & \textbf{Unbroken ciphertext (top) and raw output from joint EM, aligned by word (bottom)} \\
    \midrule
    \textbf{C13} & \wa{1425163526}{marzi}\wb{01625}{era}\wa{2931253115}{stato}\wb{1626320163215}{ricerco}\wa{2326}{di}\wb{253402802761160}{auelenare}\wa{293461}{sua} \\[2.5pt]
    \textbf{C14} & \wa{2926212715162625}{signoria}\wb{1603401602723262959261425}{reuerendissima}\wa{36}{\_}\wb{262895}{ilcu}\wa{2634282615}{iulio} \\[2.5pt]
    \textbf{C15} & \wa{1226212826152815}{figliolo}\wb{272531341625280}{naturale}\wa{23028}{del}\wb{23343225}{duca}\wa{37280292527}{atolesan} \\[2.5pt]
    \textbf{C16} & \wa{231615}{dro}\wgap\wa{232644}{di\#\#}\wb{36}{\_}\wa{76}{di}\wb{290273525}{senza}\wa{29251934}{sapu} \\[2.5pt]
    \textbf{C17} & \wa{3125}{ta}\wb{142625}{mia} \\[2pt]
    \midrule
    \textbf{Italian} & \ldots\ Marzi, era stato ricerco di auelenare sua signoria reuerendissima \ldots\ Iulio figliolo naturale del duca [Alesandro] \ldots\ senza saputa mia. \\
    \textbf{English} & \ldots\ Marzi, he had been asked to poison his most reverend lordship \ldots\ Giulio, natural son of Duke Alessandro \ldots\ without my knowledge. \\
    \midrule
    \textbf{Key} & \texttt{/} gap \hspace{0.65em} \texttt{\_} word break \hspace{0.65em} \texttt{\#} ignored glyph \hspace{0.65em} \texttt{[ ]} editorial correction \\
    \bottomrule
  \end{tabular*}
  \caption{Decipherment of \cipher{Cosimo~I}'s August 1539 dispatch (R4054).}
  \label{fig:cosimo-r4054}
\end{figure*}

\subsection{Segmented Ciphers}
\label{sec:classics}

When the ciphertext is already segmented, the comparison is less clear-cut (Table~\ref{tab:main-results}).
Joint EM wins decisively only on \cipher{Copiale}, whose word breaks and multi-letter readings disadvantage solvers that assign one letter per cipher element.
It nearly ties the best baseline on \cipher{Borg}.
On \cipher{Zodiac-408}, it falls well behind CTTS: joint EM suffers when observations per cipher element drop too low (here fewer than ten), as we also see on an artificial cipher (Appendix Figure~\ref{fig:artificial}). With so little data, multi-letter readings give it too much freedom.
When we rerun joint EM with the prior knowledge that every \cipher{Zodiac-408} reading is a single letter, it comes close to CTTS (Table~\ref{tab:main-results}).
Plain EM stays far behind.
Here, however, the LM can matter as much as the method. With its own LM, CrypTool~2 rises from about 30\% to over 90\% (Table~\ref{tab:own-data}). With smoothing and an LM that favors the Zodiac killer's other letters, plain EM also reaches about 90\%.\footnote{We follow \citet{berg-kirkpatrick-klein-2013-decipherment} (Table~\ref{tab:zodiac-lm}), who report 90\%. An analyst rarely has such letters in advance, so in Table~\ref{tab:main-results}, plain EM (20\%) uses general text without smoothing.}
Three ciphers are too few to be certain, but CTTS remains a strong choice when boundaries are known and readings are single letters.

\subsection{Case Study: A Medici Letter}
\label{sec:candidates}

To see how joint EM behaves when no key is known, we fit the solver on
13 unsegmented letters of \cipher{Cosimo~I} de'~Medici and decode a
fourteenth held-out letter. Figure~\ref{fig:cosimo-r4054} shows the solver's raw
output on a held-out passage alongside our spaced Italian reading and English
translation.

\begin{figure*}[t]
  \centering
  \includegraphics[width=\textwidth,trim=0 0 0 11pt,clip]{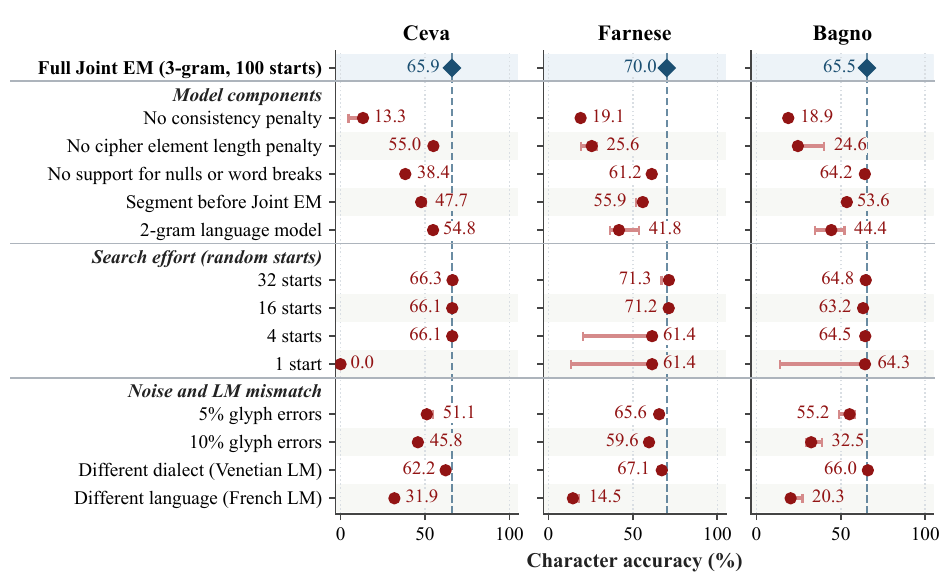}\vspace{-4pt}
  \caption{Ablations and stress tests on three unsegmented Italian archives (character accuracy, \%). Each row removes one component or changes one setting. Points show medians and bars show ranges across three runs.}
  \label{fig:ablations}
\end{figure*}

Without a known key, statistical scores alone cannot prove a reading, so
independent historical records provide our external check. In all three runs, the decoded letter
describes a poisoning accusation and names \emph{Giulio}, natural son of Duke
\emph{Alessandro} de'~Medici, along with several other people from the same
affair, matching historical accounts (\citealp{ferrai-1882-cosimo}; details in
Appendix~\ref{app:settings}). None of these people appears in the LM's
reference text. Even where wrong readings or ciphertext errors break individual words,
the recovered text stays readable enough to identify the historical event.
\section{Ablations and Error Robustness}
\label{sec:ablations}

Figure~\ref{fig:ablations} ablates model components, search effort,
transcription noise, and LM mismatch across three unsegmented Italian archives.

\noindent\textbf{Model Components.}
The consistency penalty, which includes the cipher element length penalty (Eq.~\ref{eq:sigma}), matters most: without it, accuracy collapses on
all three archives. If we remove only the length penalty, accuracy
collapses on \cipher{Farnese} and \cipher{Bagno}, but drops less on
\cipher{Ceva}, where all regular cipher elements have two digits. Segment before Joint EM also
trails on all three, as in Table~\ref{tab:main-results}, because it cannot revise
boundaries and key together. A 2-gram LM narrows the search less, and even its
best-scoring starts stay well below those of the 3-gram LM (Appendix
Figure~\ref{fig:sec6-diagnostics}b).

Without support for nulls or word breaks, joint EM reads them as
letters instead, which hurts \cipher{Ceva} and \cipher{Farnese}.\footnote{We
remove both together, because nulls sometimes stand between words
\citep{lang-etal-2025-instructions}, where joint EM can read them as word
breaks.} \cipher{Bagno} has neither and barely changes.

\noindent\textbf{Search Effort, Noise, and LM Mismatch.}
With few random starts, accuracy varies between runs. With more starts,
it settles close to the full model well within our search budget. Glyph errors (an equal mix of substitutions, deletions,
and insertions; Appendix~\ref{app:errors}) lower accuracy everywhere: at 10\%,
\cipher{Bagno}, the shortest of the three texts, loses half its accuracy. Joint EM is robust to a related dialect
(Venetian), but a different language (French) causes a near collapse.

\section{Limitations}
\label{sec:limitations}

\noindent\textbf{Spacing, Boundaries, and Polyphony.}
Our solver outputs unspaced plaintext (with \texttt{\_} marking learned word
breaks), so restoring conventional spacing remains a post-processing step.
Distinct segmentations can also yield identical plaintext, such as \emph{me} as
one cipher element or as \emph{m} and \emph{e}.
Polyphonic ciphers also fall outside our model. In the \cipher{Biglia} letters
(Table~\ref{tab:archive-sources}), \texttt{01} can mean \emph{me},
\emph{ge}, or \emph{ve}.

\noindent\textbf{Language Model and Long Readings.}
Our 3-gram LM sees only two letters of context, and a reading must be in the assignment
inventory (Table~\ref{tab:app-settings}). Even on GPUs, higher orders or larger inventories
quickly make the search space too large. With long readings, joint EM often finds the
boundaries but misses the reading (Table~\ref{tab:by-length}), so the neighboring readings do
not suffer. EM also relies on readings that recur in unrelated words, such as \emph{con} in
\emph{conoscere} and \emph{incontrare}. Whole-word codes (e.g., names or places) instead repeat one word, usually only a few times,
and often exceed our four-letter limit. For these codes, joint EM often writes the
same wrong letters in every run, so agreement between runs does not guarantee correctness.

\noindent\textbf{Search Settings and Model Assumptions.}
On an undeciphered archive, we cannot verify beforehand whether the true key
attains the highest score or how many starts and updates EM needs (see Section~\ref{sec:method-opt} for how we select a key and Section~\ref{sec:candidates} for how we check it). The ciphertext must be long enough (Appendix Figure~\ref{fig:artificial}), and the reference text
in the right language (Section~\ref{sec:ablations}).

\noindent\textbf{Glyph Errors.}
Our injected errors replace, remove, or add glyphs in equal shares
(Appendix~\ref{app:errors}). Joint EM can ignore an added glyph, but when a
glyph is replaced or removed, its letter is lost (Figure~\ref{fig:ablations}).
Accuracy therefore drops for every solver we tested, although joint EM stays
ahead on \cipher{Ceva} (Appendix Figure~\ref{fig:sec6-diagnostics}a).

\section{Conclusion}
\label{sec:conclusion}

We introduced an unsupervised EM framework that jointly learns the boundaries and
the key of unsegmented substitution ciphers.
A consistency penalty and a cipher element length penalty let it recover
variable-length keys without committing to fragile early segmentations.

Across seven unsegmented Italian and French diplomatic archives, joint EM
outperforms each existing method on average, even when each gets its best
settings.
On segmented ciphers, it leads clearly only on \cipher{Copiale}, and CTTS remains
a strong choice when readings are single letters.
On a previously undeciphered letter of \cipher{Cosimo~I} de'~Medici with no known key,
joint EM recovers readable passages that match historical accounts.
Extending it to higher-order LMs, polyphony, and rare whole-word codes is a natural next step. \conclusionrelease

\disclosuressection

\FloatBarrier
\label{meta:main-body-end}
\newpage
\bibliography{references}
\bibliographystyle{acl_natbib}
\clearpage\appendix\twocolumn[\begin{center}\Large\bfseries Appendix Category 1: Replication Details\end{center}\vspace{0.5em}]
\numberwithin{equation}{section}
\setcounter{table}{0}
\renewcommand{\thetable}{B\arabic{table}}
\renewcommand{\theHtable}{B\arabic{table}}
\renewcommand{\dbltopfraction}{0.9}
\setlength{\emergencystretch}{1em}
\providecommand{\appbullets}{%
  \setlength{\leftmargin}{1.2em}%
  \setlength{\labelwidth}{0.6em}%
  \setlength{\labelsep}{0.5em}%
  \setlength{\topsep}{2pt}%
  \setlength{\partopsep}{0pt}%
  \setlength{\itemsep}{2pt}%
  \setlength{\parsep}{0pt}}

\section{Model Details}
\label{app:inference}\label{app:regularization}

\subsection{Forward Recursion}
\label{app:transitions}

The likelihood of a passage sums over every way to divide it into cipher elements and every way to assign readings to them.
We compute this sum from left to right.
Let $x$ be a passage of $|x|$ glyphs, and let $h$ range over the $C$ contexts of the character 3-gram LM $P_3$.
The row vector $\alpha_j$ holds, for each context $h$, the total probability of all partial analyses of $x_{1:j}$ that end in $h$.

At each step, the model ignores a single glyph with probability $\eta$, or reads a cipher element of at most $K_c$ glyphs as some $u\in\mathcal U$.
The set $\mathcal U$ contains the single letters, the multi-letter readings, the marked word break \texttt{\_}, and the null $\emptyset$.
For $j=1,\dots,|x|$, the recursion is
\begin{align}
  \alpha_j ={}& \sum_{k=1}^{\min(j,K_c)}\sum_{u\in\mathcal U}
    \alpha_{j-k}\,\theta(x_{j-k+1:j}\mid u)\,T_u \nonumber\\
  &+ \eta\,b(x_j)\,\alpha_{j-1}.
  \label{eq:fwd}
\end{align}
Here $\theta(\cdot\mid u)$ is the channel distribution over cipher elements for $u$, and the matrix $T_u$ moves probability between LM contexts.
An ignored glyph is drawn from a uniform glyph distribution $b$ (Section~\ref{app:model-settings}) and leaves the context unchanged.
The recursion starts from the empty context, with $\alpha_0(\varepsilon)=1$ and $0$ elsewhere.
The passage likelihood is
\begin{equation}
  Z_\theta(x)=\sum_h \alpha_{|x|}(h).
\end{equation}

We build the transitions from the LM.
For a letter, the space, or a multi-letter reading $u$, let $h\oplus u$ be the context reached from $h$ after appending $u$, and define
\begin{equation}
  \begin{aligned}
    W_u(h,h\oplus u) &= \frac{a_u\,P_3(u\mid h)}{b_h},\\
    b_h &= 1+\sum_{|u|>1} a_u\,P_3(u\mid h),
  \end{aligned}
  \label{eq:wu}
\end{equation}
with all other entries of $W_u$ equal to $0$.
Inside a multi-letter reading, $P_3$ excludes the space and is renormalized.
The prevalence $a_u\in[0,1]$ scales the LM probability of a multi-letter reading, and $b_h$ makes the weights out of each context sum to $1$.
Single letters and the space stay fixed at $a_u=1$, and their probabilities already sum to $1$ under $P_3$; that sum is the leading $1$ in $b_h$.

A plaintext word space is marked by a cipher element with probability $p$ and left unmarked otherwise.
Let $\rho_h$ be the null rate in context $h$ ($\rho_{\mathrm{sp}}$ after a space and $\rho_{\mathrm{mid}}$ inside a word), and let $W_{\mathrm{sp}}$ be the matrix $W_u$ for the space.
With $G=(1-\eta)\operatorname{diag}(1-\rho_h)$, the three kinds of transition are
\begin{equation}
  \begin{aligned}
    T_u &= G\bigl(I+(1-p)W_{\mathrm{sp}}\bigr)W_u,\\
    T_{\mathtt{\_}} &= G\,p\,W_{\mathrm{sp}},\\
    T_\emptyset &= (1-\eta)\operatorname{diag}(\rho_h).
  \end{aligned}
\end{equation}
The first line covers letters and multi-letter readings; the factor $I+(1-p)W_{\mathrm{sp}}$ allows one unmarked space directly before the reading.
Both belong to the same step, so $G$ applies once and no null or ignored glyph can fall between them.
The second line covers a marked word break, and the third covers a null, which leaves the context unchanged.

Because the LM forbids two spaces in a row, every row of $\sum_{u\in\mathcal U}T_u+\eta I$ sums to $1$, so $Z_\theta(x)\le 1$.
Because each row of $T_u$ has at most two nonzero entries, forward--backward takes $O(|x|\,K_c\,|\mathcal U|\,C)$ time and $O(|x|\,C)$ memory per passage.

\subsection{Updating the Reading Weights}
\label{app:prevalences}\label{app:reading-weights}

The prevalence $a_u$ of a multi-letter reading also appears in the normalizers $b_h$, so its M-step has no closed form.
We use simultaneous minorize--maximize (MM) steps instead.
Let $N_u$ be the expected number of times reading $u$ is used, and let $M_h$ be the expected number of plaintext departures from context $h$, including both marked and unmarked spaces because $W_{\mathrm{sp}}$ shares the normalizer $b_h$.
The part of the expected complete-data log-likelihood that depends on the prevalences is
\begin{equation}
  \sum_{|u|>1} N_u\ln a_u-\sum_h M_h\ln b_h.
  \label{eq:mm-obj}
\end{equation}
Replacing each $\ln b_h$ with its tangent at the current weights gives a lower bound that separates across readings, and maximizing it on $[0,1]$ yields
\begin{equation}
  a_u \leftarrow \min\!\left\{1,\;
    \frac{N_u}{\sum_h M_h\,P_3(u\mid h)/b_h}\right\},
  \label{eq:mm-step}
\end{equation}
with $b_h$ held at its current value.
The cap keeps $a_u\in[0,1]$, and no step lowers Eq.~\eqref{eq:mm-obj}.

\subsection{Penalized Inference and Bounds}
\label{app:bounds}\label{app:penalty-update}

The consistency penalty encourages each cipher element $e$ to keep the same few readings across all of its occurrences $\mathcal O_e$ in the fitting text.
Let $q_o(u)$ be the posterior probability that span $o\in\mathcal O_e$ is segmented as $e$ and assigned $u$.
For a posterior $Q$ with these marginals, Eq.~\eqref{eq:consistency} charges $\mathcal R(Q)=\sum_{e,u}\sigma_e\max_{o\in\mathcal O_e} q_o(u)$.

Because the maximum ties together all occurrences of $e$, forward--backward cannot apply $\mathcal R(Q)$ directly.
We therefore introduce local dual penalties $d_o(u)$ for each occurrence and reading, satisfying
\begin{equation}
  d_o(u)\ge 0,\qquad \sum_{o\in\mathcal O_e} d_o(u)\le\sigma_e.
\end{equation}
For a given $d$, forward--backward multiplies $\theta(e\mid u)$ at span $o$ by $\exp(-d_o(u))$, yielding a partition function $Z_\theta^d(x_r)$ for each fitting passage $x_r$ and a penalized posterior $Q_d$.
Writing $q_o(u)$ for the marginals of $Q_d$ and $P$ for the unpenalized posterior, we compute
\begin{align}
  H(d) &= \sum_r \ln Z_\theta^d(x_r), \nonumber\\
  \Delta_{eu} &= \sigma_e\max_{o\in\mathcal O_e} q_o(u)
    -\sum_{o\in\mathcal O_e} d_o(u)\,q_o(u),
  \label{eq:entry-gap}
\end{align}
and combine them into the lower bound
\begin{align}
  L(d) &= H(d)-\sum_{e,u}\Delta_{eu} \nonumber\\
  &= \sum_r \ln Z_\theta(x_r) - D_{\mathrm{KL}}(Q_d\Vert P) - \mathcal R(Q_d).
  \label{eq:lower-bound}
\end{align}
The second line evaluates the penalized objective $J$ at $Q_d$, so $L(d)\le J$.
By weak duality, $J\le H(d)$.
The constraints on $d$ keep every gap $\Delta_{eu}\ge 0$, so $H(d)-L(d)$ bounds the remaining approximation error.
We use $L(d)$ as the fitting score in Figure~\ref{fig:sec6-diagnostics}.

To tighten both bounds, Algorithm~\ref{alg:joint-em} updates $d$ once per EM iteration and refines it after the last update.
We update each pair $(e,u)$ separately and drop $u$ from the notation.
We first remove each occurrence's current penalty from its log-odds and project onto the simplex with budget $\sigma_e$:
\begin{equation}
  \begin{aligned}
    v_o &= d_o+\ln\frac{q_o}{1-q_o},\\
    \hat d_o &= \max(0,\,v_o-\tau).
  \end{aligned}
  \label{eq:app-dual-update}
\end{equation}
The threshold $\tau$ is chosen so that $\sum_{o\in\mathcal O_e}\hat d_o=\sigma_e$, setting $\hat d_o=0$ wherever $q_o=0$.
If occurrences did not interact, the new penalties would cap every occurrence's log-odds at $\tau$.
Because occurrences interact through the LM and overlapping spans, we move halfway toward this target: $d_o\leftarrow(d_o+\hat d_o)/2$.

\section{Experimental Details}
\label{app:settings}\label{app:optimization}\label{app:corpora}\label{app:inputs}

\subsection{Ciphers, Corpora, and Splits}
\label{app:splits}

\noindent\textbf{Reference keys.}
Table~\ref{tab:archive-sources} lists who published each reference key. Contemporary clerk plaintexts corroborate \cipher{Ceva} and correct some entries of the published \cipher{Nunzio} and \cipher{Acciaiuoli} keys, and a second, independent solution corroborates \cipher{L'Abb\'e}.

\smallskip
\noindent\textbf{The Medici letter.}
\cipher{Cosimo~I} has no known key. The key in the same archive (DECODE R4033) belongs to earlier letters in a different cipher. The held-out letter (DECODE R4054, August 1539) names Biagio della Campana, Giovan Francesco da Mantova, Marzi, and Giulio, all documented in a poisoning accusation from the same year \citep[pp.~127, 133--135, 276--284]{ferrai-1882-cosimo}.

\begin{table*}[t]
  \let\cipher\textup
  \centering
  \footnotesize
  \setlength{\tabcolsep}{3pt}
  \begin{tabular}{@{}lllll@{}}
    \toprule
    \textbf{Cipher} & \textbf{Language} & \textbf{Date} & \textbf{Archive and record IDs} & \textbf{Reference key} \\
    \midrule
    \multicolumn{5}{@{}l}{\emph{Unsegmented benchmarks}} \\
    \cipher{Ceva}       & Italian & 1632--33 & DECODE R75, 14 of R5626--51 (AAV F346) & \citet{lasry-megyesi-kopal-2021-papal}$^*$ \\
    \cipher{Nunzio}     & Italian & 1736 & DECODE R26, R179--188 (AAV S423) & \citet{lasry-megyesi-kopal-2021-papal}$^*$ \\
    \cipher{Farnese}    & Italian & 1542 & DECODE R92 & \citet{klee-2026-farnese} \\
    \cipher{Acciaiuoli} & Italian & 1758--60 & DECODE R25, R195--201 (AAV P117) & \citet{lasry-megyesi-kopal-2021-papal}$^*$ \\
    \cipher{Bagno}      & Italian & 1652 & DECODE R5622 & George Lasry \citep{bourdeau-etal-2026-cyphersolver} \\
    \cipher{L'Abb\'e}   & French  & 1577 & BnF fr.~3198, nos.~30 \& 37 & Angus Robinson \citep{bourdeau-etal-2026-cyphersolver} \\
    \cipher{Kauderbach} & French  & 1754--56 & DECODE R1043--44, R2078 (KHA) & \citet{bourdeau-etal-2026-cyphersolver} \\
    \addlinespace
    \multicolumn{5}{@{}l}{\emph{Benchmarks with given sign boundaries}} \\
    \cipher{Zodiac-408} & English & 1969 & Public & Published plaintext \\
    \cipher{Borg}       & Latin   & 17th c.\ (?) & BAV Borg.\ lat.\ 898 & \citet{aldarrab-2017-manuscripts} \\
    \cipher{Copiale}    & German  & 18th c. & DECODE R2 (private collection) & \citet{knight-etal-2011-copiale} \\
    \addlinespace
    \multicolumn{5}{@{}l}{\emph{Historical case without a known key}} \\
    \cipher{Cosimo~I}   & Italian & 1538--39 & DECODE R4039--54 (not R4040, R4051) & None \\
    \addlinespace
    \multicolumn{5}{@{}l}{\emph{Polyphonic example (not evaluated)}} \\
    \cipher{Biglia}     & Italian & 1565 & Ambrosiana, Trotti 22, fols.\ 6v--7v & Brice Dudout \citep{bourdeau-etal-2026-cyphersolver} \\
    \bottomrule
  \end{tabular}
  \caption{Archival sources. $^*$:~with corrections and additions from \citet{bourdeau-etal-2026-cyphersolver}. We transcribed \cipher{Ceva} and \cipher{Cosimo~I} from the DECODE images. AAV: Archivio Apostolico Vaticano; BAV: Biblioteca Apostolica Vaticana; BnF: Biblioth\`eque nationale de France; KHA: Koninklijk Huisarchief.}
  \label{tab:archive-sources}
\end{table*}

\begin{table*}[t]
  \let\cipher\textup
  \centering
  \footnotesize
  \setlength{\tabcolsep}{2pt}
  \renewcommand{\arraystretch}{1.05}
  \begin{tabular*}{\textwidth}{@{\extracolsep{\fill}}lrlccccrrll@{}}
    \toprule
    \textbf{Cipher} &
    \shortstack{\textbf{Fit}\\\textbf{(glyphs)}} &
    \shortstack[l]{\textbf{Held-out split}\\\textbf{(glyphs)}} &
    \shortstack{\textbf{Regular}\\\textbf{entries} $n$} &
    \shortstack{\textbf{Width}\\\textbf{(glyphs)}} &
    \shortstack{\textbf{Reading}\\\textbf{(letters)}} &
    \shortstack{\textbf{Homophones}\\\textbf{(mean / max)}} &
    \shortstack{\textbf{Med.}\\\textbf{obs.}} &
    \textbf{Nulls} &
    \shortstack[l]{\textbf{Word}\\\textbf{break}} &
    \shortstack[l]{\textbf{Whole-word}\\\textbf{codes}} \\
    \midrule
    \multicolumn{11}{@{}l}{\emph{Unsegmented benchmarks}} \\
    \cipher{Ceva}       & 18,881 & R5635 (1,450)       & 71 & 1, 2, 3 & 1--4 & 2.1 / 3 & 82\phantom{.5}   & 10 & Yes (\texttt{6}) & 245 (3-digit) \\
    \cipher{Nunzio}     & 10,483 & R186--188 (7,400)   & 61 & 1, 2, 4 & 1--3 & 1.5 / 2 & 41.5 & 1 & No                & 167 (4-digit) \\
    \cipher{Farnese}    & 6,411  & None                & 29 & 1, 2\phantom{, 4} & 1--4 & 1.0 / 1 & 124\phantom{.5}  & 1 & No                & 3 abbrev.\ titles \\
    \cipher{Acciaiuoli} & 6,231  & R196--199 (1,762)   & 65 & 1, 2, 4 & 1--3 & 1.4 / 2 & 22\phantom{.5}   & 1 & No                & 107 (4-digit) \\
    \cipher{Bagno}      & 3,404  & None                & 46 & 1, 2, 4 & 1--5 & 1.3 / 3 & 15\phantom{.5}   & 0 & No                & 44 (4-digit) \\
    \cipher{L'Abb\'e}   & 911    & None                & 28 & 1, 2\phantom{, 4} & \padto{1--4}{1} & 1.3 / 2 & 15.5 & 0 & Yes (\texttt{6})  & 0 \\
    \cipher{Kauderbach} & 6,096  & None                & 56 & 1, 2\phantom{, 4} & 1--4 & 1.0 / 1 & 38\phantom{.5}   & 2 & No                & 0 \\
    \addlinespace
    \multicolumn{11}{@{}l}{\emph{Benchmarks with given sign boundaries (sizes in signs)}} \\
    \cipher{Zodiac-408} & 408    & None                 & \multicolumn{2}{c}{\phantom{1}54 distinct signs}  & \padto{1--4}{1} & 2.3 / 7 & 7.5 & 0 & No   & 0 \\
    \cipher{Borg}       & 10,812 & 25 pp.\ (7,809)     & \multicolumn{2}{c}{\phantom{1}49 distinct signs}  & \padto{1--4}{1+} & 1.0 / 1 & 24\phantom{.5}  & 0 & No   & Abbreviations \\
    \cipher{Copiale}    & 18,273 & 1,219 lines (52,210) & \multicolumn{2}{c}{136 distinct signs} & \padto{1--4}{1+} & 2.0 / 7 & 100\phantom{.5} & 21 & Yes & Logograms \\
    \addlinespace
    \multicolumn{11}{@{}l}{\emph{Historical case without a known key}} \\
    \cipher{Cosimo~I}   & 7,098  & R4054 (2,137)       & \multicolumn{8}{l@{}}{Continuous digits; key and entry statistics unknown} \\
    \bottomrule
  \end{tabular*}
  \caption{Cipher and key statistics for all eleven ciphers. \emph{Width} covers all cipher elements, including word breaks and whole-word codes. \emph{Homophones} gives the mean and maximum number of cipher elements per letter (1 means no homophones), and \emph{Med.\ obs.}\ is the median number of observations per regular entry in the fitting text. A reading length of $1+$ adds abbreviations or logograms to single letters, and a glyph in parentheses marks word breaks. For segmented ciphers, sign counts and medians cover every distinct symbol of the transcription, including capitals and punctuation marks.}
  \label{tab:cipher-stats}
\end{table*}

\begin{table*}[t]
  \centering
  \footnotesize
  \setlength{\tabcolsep}{4pt}
  \renewcommand{\arraystretch}{1.05}
  \begin{tabular*}{\textwidth}{@{\extracolsep{\fill}}lp{0.26\textwidth}p{0.26\textwidth}p{0.30\textwidth}@{}}
    \toprule
    \textbf{Language} & \multicolumn{3}{l@{}}{\textbf{Reference corpus (100,000 words each)}} \\
    \midrule
    Italian & \multicolumn{3}{l@{}}{Six HistCorp Gutenberg works, 1783--1875 (Morpurgo, Radcliffe in translation, legal texts, Bey, Sacchi, Azeglio)} \\
    Venetian & \multicolumn{3}{l@{}}{\emph{I diarii} \citep{sanudo-1879-diarii}, for the LM mismatch test in Figure~\ref{fig:ablations}} \\
    French  & \multicolumn{3}{l@{}}{Eight HistCorp Paris texts (74,989 words) and PPCHF \emph{Bayart}, 1527 (25,011 words)} \\
    English & \multicolumn{3}{l@{}}{Wikipedia 2016 (Leipzig Corpora Collection), for \cipher{Zodiac-408}} \\
    Latin   & \multicolumn{3}{l@{}}{CLTK \emph{Caesar}, for \cipher{Borg}} \\
    German  & \multicolumn{3}{l@{}}{GerManC, for \cipher{Copiale}} \\
    \midrule
    \textbf{Cipher} & \textbf{Fit} & \textbf{Development} & \textbf{Held-out} \\
    \midrule
    \cipher{Ceva}    & 18,881 glyphs            & 3,418 glyphs            & R5635 (1,450 glyphs) \\
    \cipher{Borg}    & 40 pages (10,812 signs) & 10 pages (2,953 signs) & 25 pages (7,809 signs) \\
    \cipher{Copiale} & 450 lines (18,273 signs) & 100 lines (4,377 signs) & 1,219 lines (52,210 signs) \\
    \bottomrule
  \end{tabular*}
  \caption{Reference corpora, and full splits of the three ciphers with a development split.}
  \label{tab:app-corpora}
\end{table*}

\smallskip
\noindent\textbf{Reference corpora.}
Each reference corpus contains 100,000 words (Table~\ref{tab:app-corpora}).
They come from HistCorp \citep{pettersson-megyesi-2018-histcorp}, Leipzig \citep{goldhahn-etal-2012-leipzig}, CLTK \citep{johnson-etal-2021-cltk}, GerManC \citep{scheible-etal-2011-germanc}, and PPCHF \citep{kroch-santorini-2021-ppchf}.
The Italian works were verified free of Medici target names and phrases, which keeps those targets out of the LM.
Text normalization lowercases all letters and, for Italian, French, and Latin, folds historical \texttt{v}$\to$\texttt{u} and \texttt{j}$\to$\texttt{i}.

\smallskip
\noindent\textbf{Artificial ciphers.}
For Table~\ref{tab:artificial}, we encipher passages of Sanudo's diaries \citeyearpar{sanudo-1879-diarii}, reports of Venetian ambassadors \citep{segarizzi-1912-relazioni}, and Voltaire's letters \citeyearpar{voltaire-1880-correspondance} with random keys, without our LM.
Two copies of each cipher follow it in element and reading lengths, homophones, nulls, word breaks, whole-word codes, and \emph{Med.\ obs.}\ (Table~\ref{tab:cipher-stats}); 2\% of their glyphs are errors.
All their whole-word codes count in the scores, unlike the unread historical ones.
For Figure~\ref{fig:artificial}, we encipher one passage of Voltaire's letters as in the \cipher{L'Abb\'e} cipher and add homophones, random in each run.
We do not use HistCiph \citep{bruton-etal-2026-histciph}: its codes stand for single letters, and its texts come from HistCorp, like most texts of our LM.

\smallskip
\noindent\textbf{Splits and passages.}
\cipher{Ceva}, \cipher{Nunzio}, and \cipher{Acciaiuoli} exclude the held-out letters in Table~\ref{tab:cipher-stats} during fitting; the other four unsegmented ciphers fit on all available passages.
\cipher{Ceva}, \cipher{Borg}, and \cipher{Copiale} also keep a development split excluded from fitting (Table~\ref{tab:app-corpora}); no reported result uses it.
The \cipher{Copiale} split omits 50 catchword lines. We remove the word spaces of \cipher{Borg}.
\cipher{Cosimo~I} fits on 13 letters and holds out R4054 for decoding.
Passages are split at archival gaps and, in some ciphers, at line breaks, and LM context resets at intervals of at most 1,000 glyphs.

\subsection{Model Settings and Optimization}
\label{app:model-settings}

\noindent\textbf{Settings.}
Table~\ref{tab:app-settings} lists all settings, seeds, and software versions.
On segmented ciphers, every cipher element is one glyph, so $K_c$ has no effect. Ignored glyphs ($\eta = 0$) and the length term of the penalty are also turned off.

\begin{table*}[t]
  \centering
  \footnotesize
  \setlength{\tabcolsep}{4pt}
  \renewcommand{\arraystretch}{1.05}
  \begin{tabular*}{\textwidth}{@{\extracolsep{\fill}}lp{0.79\textwidth}@{}}
    \toprule
    \textbf{Setting} & \textbf{Value} \\
    \midrule
    \multicolumn{2}{@{}l}{\emph{Model and inventory}} \\
    Language model & Unpruned character 3-gram, absolute discount $0.75$, adjacent spaces forbidden \\
    Length limits & $K_c = K_p = 4$ for all EM solvers and all ten benchmarks \\
    Letter strings in $\mathcal U$ & The 150 most frequent at each length from two to four \\
    Words in $\mathcal U$ & Every word of length at most $K_p$ with frequency at least $2\%$ (deduplicated) \\
    Cipher elements & All single fitting glyphs and every 2--4-glyph substring occurring at least twice in the fitting text \\
    Ignored-glyph rate $\eta$ & $0.02$ for the first 25 warmup updates, then learned in $[10^{-40}, 0.05]$ \\
    \addlinespace
    \multicolumn{2}{@{}l}{\emph{Initialization}} \\
    Starts and updates & $R = 100$ parallel starts for $T = 500$ updates, with identical budgets for plain EM \\
    Initial keys & $\mathrm{Dirichlet}(1)$; with hidden boundaries, 50 uniform starts and 50 across 25 slopes $\gamma \in [-0.5, 4.5]$ \\
    Word-break rate $p$ & Alternates between $0$ and $0.5$ across all 100 starts \\
    Null rates $\rho_{\mathrm{mid}}$, $\rho_{\mathrm{sp}}$ & Both start at $0.05$, capped at $0.5$ \\
    Prevalences $a_u$ & Start at $0.5$ for longer readings \\
    \addlinespace
    \multicolumn{2}{@{}l}{\emph{Optimization and runs}} \\
    MM steps & Five per EM iteration \\
    Marginal clipping & Active $q_o$ clipped to $[10^{-300}, 1-10^{-15}]$ \\
    Final refinement & Four steps \\
    Runs & Three per benchmark, with seeds 1601, 1602, and 1603 (CrypTool~2 and CTTS take no seed) \\
    Hardware & One NVIDIA H100 GPU (80~GB) per EM fit; 2--97 minutes for joint EM, at most 36 for EM baselines \\
    Software & Python~3.12, PyTorch~2.15.0, NumPy~2.5.5, SentencePiece~0.2.3 \\
    \addlinespace
    \multicolumn{2}{@{}l}{\emph{Baselines}} \\
    \emph{Unig} and \emph{W2} & SentencePiece vocabulary size in $\{64, 96, \ldots, 256\}$; with $^*$ (Table~\ref{tab:baseline-breakdown}), also $\{20, 24, \ldots, 60\}$ \\
    CrypTool~2 & Commit \texttt{4c8f2bb}, .NET~8; nulls enabled; 100 restarts of 500,000 simulated-annealing steps; 3- to 5-gram LMs; 4~physical CPU cores (2--89 minutes per run) \\
    CTTS & Commit \texttt{d8b7d77}, Java~21; no automatic nulls; up to 7 homophones per letter; at most 128 cipher symbols (Italian); one 300-second run with 3 threads; 4- to 6-gram LMs; 4~physical CPU cores \\
    \bottomrule
  \end{tabular*}
  \caption{Model, optimization, and baseline settings.}
  \label{tab:app-settings}
\end{table*}

\smallskip
\noindent\textbf{Ignored glyphs.}
An ignored glyph $g$ is drawn from a uniform distribution, $b(g) = 1/(V+1)$, where $V$ is the number of observed glyph types, reserving one slot for unseen glyphs.
The lower bound on $\eta$ (Table~\ref{tab:app-settings}) keeps batched GPU forward--backward finite without measurably affecting the objective.

\smallskip
\noindent\textbf{Initialization.}
With hidden boundaries, half of the starts use uniform draws, and half give each element length $\ell$ a total weight in proportion to $\exp[-\gamma(\ell-1)]$, shared at random among the elements of that length.
Positive slopes $\gamma$ favor short elements, and negative slopes favor long ones.
Starts initialized at $p = 0$ stay at $0$, so half of all starts fit a key without a marked word break.

\subsection{Decoding and Evaluation Metrics}
\label{app:metrics}

EM solvers decode with Viterbi search, using the fitted key and $d = 0$, and then read each cipher element with its discrete key entry (Section~\ref{sec:method-opt}). The other baselines apply their learned token mapping directly. We measure the output with four metrics:
\begin{list}{\textbullet}{\appbullets}
  \item \emph{Character accuracy} compares unspaced, normalized letters with the gold plaintext, which keeps the expansions of whole-word codes. On unsegmented ciphers, parts that the reference key leaves unread or uncertain do not count, for any solver. We measure it on held-out passages where a cipher has them and on fitting passages otherwise. Character accuracy can fall below zero when a solver makes more errors than there are letters; we report such values as 0.
  \item \emph{Key accuracy} is the percentage of regular key entries that a solver recovers. A missing entry counts as wrong. We exclude whole-word codes (except the abbreviated titles in \cipher{Farnese}), the separator \texttt{6} in \cipher{Ceva}, and unused or uncertain entries in \cipher{Bagno} and \cipher{Kauderbach}.
  \item \emph{Weighted key accuracy} weights each of these entries by how often it occurs in the same passages.
  \item \emph{Cipher element accuracy} is the percentage of gold cipher elements that a solver both cuts exactly and reads correctly.
\end{list}
{\widowpenalty=10000 \clubpenalty=10000 We report the last three on unsegmented ciphers only. They count a null and a word break as the same reading, because neither adds a letter.\par}

\subsection{Baselines}
\label{app:baselines}

\noindent\textbf{Segmentation and selection.}
On unsegmented ciphers, all four pre-segmented baselines run under three automatic segmentations:
\begin{list}{\textbullet}{\appbullets}
  \item \emph{Unig} trains deterministic SentencePiece Unigram \citep{kudo-2018-subword,aldarrab-may-2022-segmenting} on fitting passages only, with a maximum token length of four glyphs.
  \item \emph{W2} trains the same model with a maximum token length of two glyphs.
  \item \emph{Pairs} cuts each passage left to right into non-overlapping two-glyph tokens.
\end{list}
For \emph{Unig} and \emph{W2}, we choose the vocabulary $\mathcal V$ among the sizes in Table~\ref{tab:app-settings} that minimizes
\begin{equation}
  \mathrm{NLL}_{\mathrm{fit}} + \sum_{|t|>1}\bigl(|t|\,H_1 + \ln|\mathcal V|\bigr),
\end{equation}
where $\mathrm{NLL}_{\mathrm{fit}}$ is the empirical negative log-likelihood of the fitting text, the sum runs over distinct multi-glyph token types $t$, and $H_1$ is the fitting unigram glyph entropy in nats.
Table~\ref{tab:baseline-breakdown} lists each baseline's highest-accuracy segmentation and LM order on every archive.

\smallskip
\noindent\textbf{Plain EM on \cipher{Zodiac-408}.}
\citet[p.~875]{berg-kirkpatrick-klein-2013-decipherment} build their LM from Google N-grams and ``a small corpus (about 2K words) of plaintext messages authored by the Zodiac killer,'' and it ``favors the Zodiac corpus with weight 0.9.''
They also add 0.1 to the expected counts, a value tuned on automatically generated ciphers.
The killer's other messages share phrases, vocabulary, and style with the solved text.
Our rerun of their setup (Table~\ref{tab:zodiac-lm}) uses general text from Wikipedia and mixes the n-gram orders equally.
In Table~\ref{tab:main-results}, our plain EM uses the LM of joint EM, built only from the general reference text (Wikipedia), and no smoothing during EM.

\smallskip
\noindent\textbf{CrypTool~2 and CTTS.}
Table~\ref{tab:app-settings} lists the version, budget, and structural limits of each tool.
The symbol cap of the Italian CTTS configuration rules out \emph{Pairs} on \cipher{Farnese}.
Table~\ref{tab:own-data} repeats the runs with each tool's own language data.
CrypTool~2 stops after a fixed number of steps, but CTTS keeps searching until we stop it.
Searching up to three times longer (by pooling three runs) does almost nothing: on all seven unsegmented ciphers (Table~\ref{tab:main-results}), it adds only one to two points on average.

\smallskip
\noindent\textbf{Segment before Joint EM.}
This baseline runs joint EM on fixed multi-glyph tokens; single-glyph skipping is therefore disabled ($\eta = 0$).

\smallskip
\noindent\textbf{Single-letter ceilings.}
For Table~\ref{tab:ceilings}, we fix each tool's strongest segmentation and solve a span-aligned maximum-weight assignment from token types to single letters.
The assignment obeys that tool's structural limits: optional nulls for CrypTool~2, and up to seven homophones per letter with no automatic nulls for CTTS.

\subsection{Error Injection}
\label{app:errors}

For the error-robustness stress test (Figure~\ref{fig:ablations} and Figure~\ref{fig:sec6-diagnostics}a), we inject balanced glyph errors into unsegmented \cipher{Ceva} at rates of $0\%$, $5\%$, $10\%$, and $15\%$, and into \cipher{Farnese} and \cipher{Bagno} at $5\%$ and $10\%$.
Each error type accounts for about one third:
\begin{list}{\textbullet}{\appbullets}
  \item A \emph{substitution} replaces a glyph with a different one drawn uniformly from the fitting alphabet.
  \item A \emph{deletion} removes a glyph.
  \item An \emph{insertion} places a uniformly drawn different glyph before the position.
\end{list}
Errors are nested within each run seed, so the $5\%$ errors are a subset of the $10\%$ errors, which are a subset of the $15\%$ errors.
The baselines keep their best settings from the text without errors, but retrain the segmentation.

\clearpage
\tightfloatpages
\stepcounter{section}
\setcounter{table}{0}
\renewcommand{\thetable}{C\arabic{table}}
\renewcommand{\theHtable}{C\arabic{table}}
\setcounter{figure}{0}
\renewcommand{\thefigure}{C\arabic{figure}}
\renewcommand{\theHfigure}{C\arabic{figure}}

\begin{table*}[p]
  \centering
  {\Large\bfseries Appendix Category 2 (Appendix C): Complementary Tables and Figures\par}
  \bigskip
  \footnotesize
  \setlength{\tabcolsep}{2.2pt}
  \renewcommand{\arraystretch}{1.05}
  \begin{tabular*}{\textwidth}{@{\extracolsep{\fill}}lccccc@{}}
    \toprule
    \textbf{Cipher} &
    \textbf{Joint EM} &
    \textbf{Seg.\ bef.\ Joint EM} &
    \textbf{Plain EM} &
    \textbf{CrypTool~2} &
    \textbf{CTTS} \\
    \midrule
    \multicolumn{6}{@{}l}{\textbf{Unsegmented ciphers} \quad (Character accuracy, \%)} \\
    \cipher{Ceva} & 64.6--66.3 & 47.4--50.3 \padto{(Unig)}{(Unig)} & \phantom{0}6.8--18.6 \padto{(Pairs)}{(W2)} & 45.4--46.6 \padto{(Pairs, 4g)}{(W2, 5g)} & 38.4--38.7 \padto{(Pairs, 4g)}{(W2, 5g)} \\
    \cipher{Nunzio} & 75.3--75.7 & 56.5--58.2 \padto{(Unig)}{(W2)} & 14.8--20.8 \padto{(Pairs)}{(Unig)} & 27.6--27.9 \padto{(Pairs, 4g)}{(W2, 3g)} & 34.5--39.2 \padto{(Pairs, 4g)}{(Pairs, 5g)} \\
    \cipher{Farnese} & 69.9--71.3 & 52.0--56.9 \padto{(Unig)}{(W2$^*$)} & 38.3--56.0 \padto{(Pairs)}{(W2$^*$)} & 22.5--22.8 \padto{(Pairs, 4g)}{(W2, 5g)} & 54.6--58.2 \padto{(Pairs, 4g)}{(W2$^*$, 5g)} \\
    \cipher{Acciaiuoli} & 67.0--69.7 & 48.6--57.3 \padto{(Unig)}{(W2)} & 39.2--45.5 \padto{(Pairs)}{(W2)} & 23.8--54.4 \padto{(Pairs, 4g)}{(W2$^*$, 5g)} & 55.1--55.1 \padto{(Pairs, 4g)}{(W2, 5g)} \\
    \cipher{Bagno} & 64.8--65.9 & 51.9--53.8 \padto{(Unig)}{(W2$^*$)} & 46.8--51.5 \padto{(Pairs)}{(W2$^*$)} & 27.5--30.2 \padto{(Pairs, 4g)}{(W2, 4g)} & 59.5--59.5 \padto{(Pairs, 4g)}{(W2$^*$, 6g)} \\
    \cipher{L'Abb\'e} & 82.0--82.9 & 69.6--78.6 \padto{(Unig)}{(W2$^*$)} & \phantom{0}0.0--45.6 \padto{(Pairs)}{(W2$^*$)} & 23.5--32.9 \padto{(Pairs, 4g)}{(W2$^*$, 3g)} & 78.8--78.8 \padto{(Pairs, 4g)}{(W2$^*$, 6g)} \\
    \cipher{Kauderbach} & 52.2--54.9 & 57.3--63.4 \padto{(Unig)}{(W2$^*$)} & 30.5--50.9 \padto{(Pairs)}{(W2)} & 26.9--30.8 \padto{(Pairs, 4g)}{(W2$^*$, 4g)} & 50.7--57.4 \padto{(Pairs, 4g)}{(W2$^*$, 5g)} \\
    \midrule
    \multicolumn{6}{@{}l}{\textbf{Segmented ciphers} \quad (Character accuracy, \%)} \\
    \cipher{Zodiac-408} & \phantom{0}8.8--40.4 & -- & \phantom{0}0.0--2.7\phantom{0} \phantom{(Pairs)} & 23.5--31.1 \padto{(Pairs, 4g)}{(4g)} & 15.0--96.3 \padto{(Pairs, 4g)}{(5g)} \\
    \cipher{Zodiac-408} ($K_p=1$) & 86.5--86.5 & -- & 17.2--38.0 \phantom{(Pairs)} & 23.5--31.1 \padto{(Pairs, 4g)}{(4g)} & 15.0--96.3 \padto{(Pairs, 4g)}{(5g)} \\
    \cipher{Borg} & 95.6--96.2 & -- & 95.4--95.6 \phantom{(Pairs)} & 30.5--30.8 \padto{(Pairs, 4g)}{(3g)} & 97.0--97.0 \padto{(Pairs, 4g)}{(5g)} \\
    \cipher{Copiale} & 92.6--92.6 & -- & 37.4--40.0 \phantom{(Pairs)} & 43.8--47.0 \padto{(Pairs, 4g)}{(4g)} & 70.5--70.9 \padto{(Pairs, 4g)}{(5g)} \\
    \bottomrule
  \end{tabular*}
  \caption{Range of character accuracy (\%) across three runs for Table~\ref{tab:main-results}, with each baseline's strongest segmentation (Unig, Pairs, W2; Section~\ref{app:baselines}) and LM order (3g--6g). $^*$:~with the smaller vocabulary sizes in Table~\ref{tab:app-settings}.}
  \label{tab:baseline-breakdown}
\end{table*}

\begin{table*}[p]
  \centering
  \footnotesize
  \setlength{\tabcolsep}{3.0pt}
  \renewcommand{\arraystretch}{1.05}
  \begin{tabular*}{\textwidth}{@{\extracolsep{\fill}}lcccccc@{}}
    \toprule
    \textbf{Cipher} & $n$ &
    \textbf{Joint EM} &
    \textbf{Seg.\ bef.\ Joint EM} &
    \textbf{Plain EM} &
    \textbf{CrypTool~2} &
    \textbf{CTTS} \\
    \midrule
    \multicolumn{7}{@{}l}{\textbf{Unsegmented ciphers} \quad (Key \% / Weighted Key \%)} \\
    \cipher{Ceva} & 71 & \textbf{89 / 96} & 76 / 90 & 38 / 60 & 51 / 72 & 49 / 68 \\
    \cipher{Nunzio} & 61 & \textbf{85 / 98} & 59 / 87 & \phantom{0}8 / 19 & 11 / 21 & 36 / 52 \\
    \cipher{Farnese} & 29 & \textbf{66 / 96} & 52 / 85 & 45 / 72 & \phantom{0}3 / \phantom{0}7 & 52 / 87 \\
    \cipher{Acciaiuoli} & 65 & \textbf{55 / 83} & 31 / 70 & 25 / 57 & 26 / 58 & 31 / 60 \\
    \cipher{Bagno} & 46 & \textbf{50 / 89} & 37 / 79 & 28 / 73 & 13 / 45 & 33 / 77 \\
    \cipher{L'Abb\'e} & 28 & \textbf{89 / 99} & 68 / 91 & 46 / 64 & 14 / 25 & 68 / 85 \\
    \cipher{Kauderbach} & 56 & 48 / 74 & \textbf{50 / 77} & 27 / 52 & \phantom{0}9 / 21 & 29 / 56 \\
    \bottomrule
  \end{tabular*}
  \caption{Unweighted and frequency-weighted key accuracy (\%) on the seven unsegmented ciphers, median of three runs ($n$: regular key entries; metrics defined in Section~\ref{app:metrics}).}
  \label{tab:full-metrics}
\end{table*}

\begin{table*}[p]
  \centering
  \footnotesize
  \setlength{\tabcolsep}{4.0pt}
  \renewcommand{\arraystretch}{1.05}
  \begin{tabular*}{\textwidth}{@{\extracolsep{\fill}}lccc@{}}
    \toprule
    \textbf{Cipher} &
    \textbf{Joint EM (ref.)} &
    \textbf{CrypTool~2 (actual / ceiling)} &
    \textbf{CTTS (actual / ceiling)} \\
    \midrule
    \multicolumn{4}{@{}l}{\textbf{Unsegmented ciphers} \quad (Cipher element accuracy, \%)} \\
    \cipher{Ceva} & 79 & 45 / 47 & 39 / 40 \\
    \cipher{Nunzio} & 84 & 19 / 64 & 25 / 28 \\
    \cipher{Farnese} & 73 & \phantom{0}3 / 41 & 45 / 46 \\
    \cipher{Acciaiuoli} & 72 & 53 / 61 & 56 / 56 \\
    \cipher{Bagno} & 76 & 24 / 54 & 70 / 73 \\
    \cipher{L'Abb\'e} & 86 & 20 / 86 & 76 / 77 \\
    \cipher{Kauderbach} & 55 & 18 / 60 & 54 / 57 \\
    \bottomrule
  \end{tabular*}
  \caption{Cipher element accuracy (\%; Section~\ref{app:metrics}), median of three runs. The \emph{ceiling} is the highest value that each tool could reach with one letter per token under its segmentation in Table~\ref{tab:baseline-breakdown} (Section~\ref{app:baselines}).}
  \label{tab:ceilings}
\end{table*}

\clearpage

\begin{table*}[t]
  \centering
  \footnotesize
  \setlength{\tabcolsep}{3.0pt}
  \renewcommand{\arraystretch}{1.05}
  \begin{tabular*}{\textwidth}{@{\extracolsep{\fill}}lrrrlrrl@{}}
    \toprule
    & & \multicolumn{3}{c}{\textbf{CrypTool~2}} & \multicolumn{3}{c}{\textbf{CTTS}} \\
    \cmidrule(lr){3-5} \cmidrule(l){6-8}
    \textbf{Cipher} & \textbf{Joint EM} & \textbf{Our text} & \textbf{Own data} & \textbf{Range (choice)} & \textbf{Our text} & \textbf{Own data} & \textbf{Range (choice)} \\
    \midrule
    \multicolumn{8}{@{}l}{\textbf{Unsegmented ciphers} \quad (Character accuracy, \%)} \\
    \cipher{Ceva} & \textbf{65.9} & 46.2 & 30.1 & 29.7--31.9 (W2, 4g) & 38.6 & 39.5 & 19.0--43.6 (Unig, 6g) \\
    \cipher{Nunzio} & \textbf{75.4} & 27.8 & 29.0 & 28.6--29.6 (W2, 4g) & 36.4 & 36.7 & 35.2--38.2 (Pairs, 5g) \\
    \cipher{Farnese} & \textbf{70.0} & 22.8 & 23.1 & 22.6--23.3 (W2$^*$, 3g) & 58.2 & 57.7 & 56.9--57.7 (W2$^*$, 5g) \\
    \cipher{Acciaiuoli} & \textbf{69.6} & 51.9 & 46.5 & 37.5--47.2 (W2$^*$, 5g) & 55.1 & 57.0 & 55.9--58.0 (W2, 6g) \\
    \cipher{Bagno} & \textbf{65.5} & 30.0 & 35.4 & 34.5--38.9 (W2$^*$, 5g) & 59.5 & 62.5 & 62.5--62.5 (W2$^*$, 6g) \\
    \cipher{L'Abb\'e} & \textbf{82.0} & 29.3 & 24.7 & 21.7--26.7 (W2, 4g) & 78.8 & 78.6 & 78.6--78.6 (W2$^*$, 5g) \\
    \cipher{Kauderbach} & 54.0 & 29.7 & 27.3 & 25.7--27.4 (Unig, 3g) & 56.5 & \textbf{56.6} & 51.7--57.0 (W2, 6g) \\
    \addlinespace[2pt]
    \emph{Average} & \textbf{68.9} & 34.0 & 30.9 &  & 54.7 & 55.5 &  \\
    \emph{$p$-value} &  & 0.016 & 0.016 &  & 0.031 & 0.031 &  \\
    \midrule
    \multicolumn{8}{@{}l}{\textbf{Segmented ciphers} \quad (Character accuracy, \%)} \\
    \cipher{Zodiac-408} & 34.3 & 30.9 & 92.9 & 84.8--93.9 (5g) & 90.9 & \textbf{96.6} & 96.6--96.6 (5g) \\
    \cipher{Borg} & 95.8 & 30.5 & 48.0 & 36.1--48.0 (5g) & \textbf{97.0} & \textbf{97.0} & 97.0--97.0 (4g) \\
    \cipher{Copiale} & \textbf{92.6} & 47.0 & 47.9 & 47.2--47.9 (4g) & 70.9 & 69.9 & 69.6--69.9 (6g) \\
    \bottomrule
  \end{tabular*}
  \caption{CrypTool~2 and CTTS with our reference text (as in Table~\ref{tab:main-results}) and with the language data that each tool ships: character accuracy (\%), median of three runs, at the best segmentation and LM order. Ranges and choices belong to the tools' own data (notation as in Table~\ref{tab:baseline-breakdown}). The $p$-values are defined as in Table~\ref{tab:main-results}.}
  \label{tab:own-data}
\end{table*}

\begin{table*}[t]
  \centering
  \footnotesize
  \renewcommand{\arraystretch}{1.05}
  \begin{tabular*}{\textwidth}{@{\extracolsep{\fill}}lcc@{}}
    \toprule
    \textbf{Reference text for the LM} & \textbf{Most likely of 100 starts (average)} & \textbf{Most likely of 1,000 starts} \\
    \midrule
    General text (Wikipedia) & 43.9 & 50.7 \\
    General text and the Zodiac killer's other letters & 85.3 & 91.7 \\
    \bottomrule
  \end{tabular*}
  \caption{Plain EM on \cipher{Zodiac-408} in our rerun of the setup of \citet{berg-kirkpatrick-klein-2013-decipherment} (Section~\ref{app:baselines}): character accuracy (\%). The first column of values is an average over many draws of 100 starts.}
  \label{tab:zodiac-lm}
\end{table*}

\begin{table*}[t]
  \centering
  \footnotesize
  \setlength{\tabcolsep}{3.0pt}
  \renewcommand{\arraystretch}{1.05}
  \begin{tabular*}{\textwidth}{@{\extracolsep{\fill}}lrccccc@{}}
    \toprule
    \textbf{Reading} & $n$ &
    \textbf{Joint EM} &
    \textbf{Seg.\ bef.\ Joint EM} &
    \textbf{Plain EM} &
    \textbf{CrypTool~2} &
    \textbf{CTTS} \\
    \midrule
    One letter & 10,723 & \textbf{82 / 80} & 75 / 71 & 69 / 49 & 68 / 20 & 68 / 65 \\
    Two letters & 1,983 & \textbf{84 / 63} & 79 / 48 & 75 / 17 & 77 / \phantom{0}0 & 73 / \phantom{0}0 \\
    Three or more letters & 518 & \textbf{72 / 18} & 46 / \phantom{0}0 & 56 / \phantom{0}0 & 48 / \phantom{0}0 & 56 / \phantom{0}0 \\
    Whole-word codes & 262 & \textbf{56 / \phantom{0}0} & \phantom{0}0 / \phantom{0}0 & 24 / \phantom{0}0 & \phantom{0}0 / \phantom{0}0 & \phantom{0}0 / \phantom{0}0 \\
    \addlinespace[2pt]
    All, with nulls and word breaks & 14,963 & \textbf{81 / 73} & 72 / 63 & 66 / 37 & 67 / 16 & 63 / 47 \\
    \bottomrule
  \end{tabular*}
  \caption{Cipher elements with correct boundaries / with correct boundaries and reading (\%), by length of the reading, pooled over the seven unsegmented ciphers, median of three runs ($n$: cipher elements; Section~\ref{app:metrics}). Settings as in Table~\ref{tab:baseline-breakdown}.}
  \label{tab:by-length}
\end{table*}

\begin{figure*}[p]
  \centering
  \includegraphics[width=\textwidth,trim=0 7pt 0 9pt,clip]{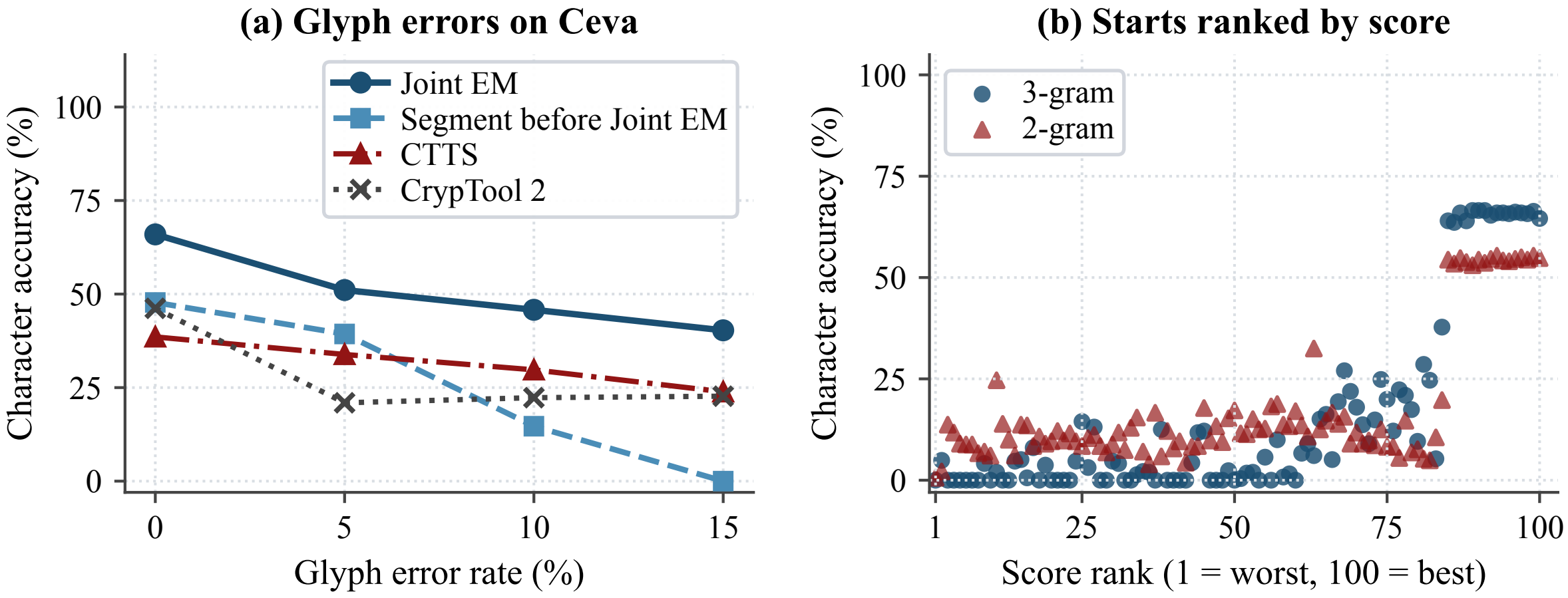}\vspace{-2pt}
  \caption{Error sensitivity and start ranking on unsegmented \cipher{Ceva}. (a)~Character accuracy as we replace, remove, or add glyphs in equal shares (Section~\ref{app:errors}). (b)~All 100 starts of one run, ranked by fitting score $L(d)$ under a 2-gram and 3-gram LM.}
  \label{fig:sec6-diagnostics}
\end{figure*}

\clearpage

\begin{table*}[p]
  \centering
  \footnotesize
  \setlength{\tabcolsep}{3.0pt}
  \renewcommand{\arraystretch}{1.05}
  \begin{tabular*}{\textwidth}{@{\extracolsep{\fill}}llrrrrrrr@{}}
    \toprule
    \textbf{Copy of} & \textbf{Text} & \textbf{Glyphs} & \textbf{Med.\ obs.} & \textbf{Joint EM} & \textbf{Seg.\ bef.\ Joint EM} & \textbf{Plain EM} & \textbf{CrypTool~2} & \textbf{CTTS} \\
    \midrule
    \cipher{Ceva} & Sanudo & 21,750 & 82 & \textbf{53.5} & 42.1 & 19.4 & 38.9 & 37.2 \\
    \cipher{Ceva} & Reports & 23,001 & 82 & \textbf{56.2} & 53.9 & 25.0 & 38.2 & 41.6 \\
    \cipher{Nunzio} & Sanudo & 10,080 & 42 & \textbf{49.7} & 41.1 & 16.0 & 25.7 & 30.4 \\
    \cipher{Nunzio} & Reports & 9,635 & 42 & \textbf{58.9} & 53.9 & 32.6 & 46.4 & 45.8 \\
    \cipher{Farnese} & Sanudo & 7,158 & 124 & \textbf{67.0} & 54.7 & 43.2 & 32.4 & 66.3 \\
    \cipher{Farnese} & Reports & 6,106 & 124 & \textbf{81.0} & 71.3 & 33.9 & 24.6 & 64.0 \\
    \cipher{Acciaiuoli} & Sanudo & 7,152 & 22 & 39.8 & 29.6 & 20.6 & 27.8 & \textbf{42.8} \\
    \cipher{Acciaiuoli} & Reports & 5,884 & 22 & \textbf{57.7} & 49.6 & 22.2 & 29.5 & 43.8 \\
    \cipher{Bagno} & Sanudo & 3,399 & 15 & 54.3 & 54.7 & 42.4 & 35.2 & \textbf{55.2} \\
    \cipher{Bagno} & Reports & 3,215 & 15 & 55.1 & 53.8 & 31.6 & 31.2 & \textbf{57.8} \\
    \cipher{L'Abb\'e} & Voltaire & 854 & 15.5 & \textbf{87.7} & 84.5 & 23.9 & 85.5 & 80.0 \\
    \cipher{L'Abb\'e} & Voltaire & 883 & 16 & \textbf{86.8} & 75.2 & 11.2 & 53.8 & 76.9 \\
    \cipher{Kauderbach} & Voltaire & 6,040 & 38 & 67.6 & \textbf{73.3} & 37.6 & 28.1 & 38.7 \\
    \cipher{Kauderbach} & Voltaire & 6,358 & 38 & 58.0 & \textbf{66.7} & 29.6 & 31.5 & 38.2 \\
    \addlinespace[2pt]
    \emph{Average} & & & & \textbf{62.4} & 57.5 & 27.8 & 37.8 & 51.3 \\
    \emph{$p$-value} & & & & & 0.078 & 0.016 & 0.016 & 0.031 \\
    \multicolumn{4}{@{}l}{\emph{Average weighted key accuracy}} & \textbf{90.7} & 83.2 & 43.4 & 42.1 & 64.8 \\
    \bottomrule
  \end{tabular*}
  \caption{Character accuracy (\%) on artificial copies of the unsegmented ciphers, one run each (Section~\ref{app:splits}). \emph{Med.\ obs.}\ is defined in Table~\ref{tab:cipher-stats}; settings and $p$-values are as in Table~\ref{tab:main-results}, with the two copies of a cipher averaged for the test. Weighted key accuracy is as in Table~\ref{tab:full-metrics}.}
  \label{tab:artificial}
\end{table*}

\begin{figure*}[p]
  \centering
  \includegraphics[width=\textwidth]{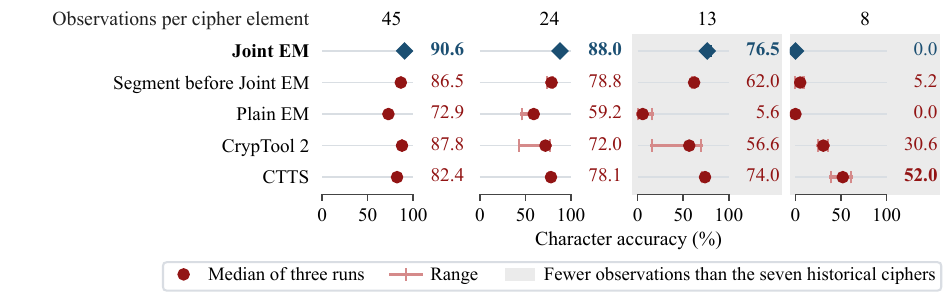}
  \caption{Character accuracy on one artificial cipher as homophony increases (Section~\ref{app:splits}). The text and its length stay the same, so each cipher element occurs less often (median on top). Joint EM's lead over Segment before Joint EM grows at first, until cipher elements become too rare. Settings are as in Table~\ref{tab:main-results}.}
  \label{fig:artificial}
\end{figure*}

\end{document}